%% file: main.tex
\pdfoutput=1
\documentclass{article}

\usepackage[preprint]{neurips_2026}

\usepackage[utf8]{inputenc}
\usepackage[T1]{fontenc}
\usepackage{amsmath,amssymb,amsthm}
\usepackage{mathtools}
\usepackage{bm}
\usepackage{booktabs}
\usepackage{array}
\usepackage{tabularx}
\usepackage{multirow}
\usepackage{graphicx}
\usepackage{nicefrac}
\usepackage{microtype}
\usepackage{xcolor}
\usepackage{enumitem}
\usepackage{placeins}
\usepackage[colorlinks=true,citecolor=blue!55!black,linkcolor=blue!55!black,urlcolor=blue!55!black,pdftitle={StratEdit: Curbing Overthinking Across 8B--550B LLMs via <0.3\% Static Weight Edits Without RL},pdfauthor={Qihong Lin, Xinyu Xie, Huabing Yan}]{hyperref}
\usepackage{url}

\newtheorem{proposition}{Proposition}

\newcommand{\KL}{\mathrm{KL}}
\newcommand{\KLtok}{\mathrm{KL}_{\mathrm{tok}}}
\newcommand{\KLEH}{\mathrm{KL}_E/\mathrm{KL}_H}
\newcommand{\Qiter}{Q_{\mathrm{iter}}}
\newcommand{\Dratio}{D_{\mathrm{edit}}/D_{\mathrm{base}}}
\newcommand{\gL}{g_L}
\newcommand{\gamL}{\gamma_L}
\newcommand{\bprot}{\beta_{\mathrm{prot}}}
\newcommand{\thinktag}{\texttt{<think>}}
\newcommand{\closethink}{\texttt{</think>}}
\newcommand{\boxedtok}{\texttt{\textbackslash boxed\{\}}}
\newcommand{\StratEdit}{StratEdit}

\setlist[itemize]{leftmargin=1.4em,itemsep=2pt,topsep=3pt}
\setlist[enumerate]{leftmargin=1.6em,itemsep=2pt,topsep=3pt}

\title{StratEdit: Curbing Overthinking Across 8B--550B LLMs via $<0.3\%$ Static Weight Edits Without RL}

\author{%
  Qihong Lin\thanks{Corresponding author.}\qquad Xinyu Xie\qquad Huabing Yan \\
  Huawei Technologies Co., Ltd. \\
  \texttt{\{linqihong1, xiexinyu9, yanhuabing\}@huawei.com}
}

\begin{document}

\maketitle

\input{sections/00_abstract}
\input{sections/01_intro}
\input{sections/02_formulation}
\input{sections/03_method}
\input{sections/04_scaling}
\input{sections/05_experiments}
\input{sections/06_mechanisms}
\input{sections/07_related}
\input{sections/08_conclusion}

{\small
\bibliographystyle{plainnat}
\setlength{\bibsep}{0.9pt plus 0.3pt}
\bibliography{references}
}

\clearpage
\appendix
\numberwithin{table}{section}
\numberwithin{figure}{section}
\numberwithin{equation}{section}

\section*{Appendix Overview}
\begin{table}[h]
\centering
\small
\begin{tabularx}{\linewidth}{@{}l X l@{}}
\toprule
\textbf{Reader Question} & \textbf{Appendix} & \textbf{Main Text} \\
\midrule
How is the single main-result weight delta obtained for each model? & \textbf{Appendix~\ref{app:algorithm}}: Algorithm \& Configurations & \S\ref{sec:method} \\
How are replay, generation, and continuation scored? & \textbf{Appendix~\ref{app:eval}}: Evaluation \& Statistics & \S\ref{sec:formulation}, \S\ref{sec:experiments} \\
How does direct length gradient relate to Fisher spectral selection? & \textbf{Appendix~\ref{app:grad_fisher}}: Direction Extraction Ablations & \S\ref{sec:method_spec}, \S\ref{sec:exp_where}, \S\ref{sec:mech_short} \\
How does \StratEdit{} compare with baselines and where are its limits? & \textbf{Appendix~\ref{app:baselines}}: Open Models, Baselines \& Boundaries & \S\ref{sec:exp_where}, \S\ref{sec:mech_gating}, \S\ref{sec:related}--\ref{sec:conclusion} \\
What changes under different pools, protection strengths, or step sizes? & \textbf{Appendix~\ref{app:deepseek}}: DeepSeek Results \& Config Ablations & \S\ref{sec:experiments} \\
How are post-answer tails, stop probabilities, and weights measured? & \textbf{Appendix~\ref{app:behavior}}: Behavior \& Parameter Anatomy & \S\ref{sec:mechanisms} \\
How are robust extraction and split-precision writing implemented? & \textbf{Appendix~\ref{app:numerics}}: Numerical Implementation \& Cost & \S\ref{sec:scaling} \\
\bottomrule
\end{tabularx}
\end{table}

\input{sections/A_algorithm}
\input{sections/B_eval}
\input{sections/C_gradient_vs_fisher}
\input{sections/D_opensource_baselines}
\input{sections/E_deepseek_ablations}
\input{sections/F_behavior_params}
\input{sections/G_numerics_cost}

\end{document}

%% file: sections/00_abstract.tex
\begin{abstract}
Long chain-of-thought reasoning models frequently continue verifying after already reaching the right answer on easy problems, inflating latency and even exhausting generation budgets or overturning correct solutions. We show that a single static weight edit modifying fewer than 0.3\% of backbone weights enables the same model to stop early on easy problems while preserving deep reasoning on hard ones, with zero inference overhead. To achieve this, we introduce \textbf{StratEdit}, an offline method that stratifies self-generated trajectories, selects length-coupled directions from empirical Fisher principal axes, and calibrates edit magnitude to a target KL divergence---requiring neither ground-truth answers nor reinforcement learning. StratEdit is effective across four model scales spanning 8B, 35B, 284B, and 550B parameters; as scale increases, the fraction of modified backbone weights drops by nearly an order of magnitude, from 0.281\% to 0.030\%. On the 550B model \texttt{DeepSeek-V4.1-Flash-0910} across nine cross-domain benchmarks, StratEdit shortens average output by 21.15\% while raising accuracy by 2.17 percentage points, cutting the easier group by 30.39\% versus 15.15\% on the harder group---roughly twice the reduction. Applying the same weight delta (12.9\,GB) directly to the subsequent checkpoint \texttt{DeepSeek-V4.1-Flash-1214} without re-extraction or recalibration further shortens outputs by 24.5\% relative to the 1214 base model while improving accuracy by 0.83 percentage points.
\end{abstract}

%% file: sections/01_intro.tex
\section{Introduction}
\label{sec:intro}

How long does a reasoning model keep thinking after first reaching the correct answer? On easy math problems, tokens generated after the first correct answer inside the thinking block account for 71\% of the reasoning trace in \texttt{Qwen3-8B} \citep{yang2025qwen3} and 82\% in \texttt{Qwen3.5-35B-A3B} \citep{qwen2026qwen35}. Extended verification occasionally catches genuine errors, yet on straightforward problems it inflates latency, induces self-overturning of correct answers, or collides with generation limits \citep{chen2024overthinking,yeo2025demystifying}. Tightening global token caps or forcing premature termination reduces token counts but indiscriminately truncates ongoing derivations: forcing \texttt{Qwen3-8B} down to the same mean length drops \texttt{MATH} accuracy by 4.8 percentage points and slashes multi-step symbolic logic accuracy by 14.4 percentage points. Ideal control must be selective---stopping early on easy problems while preserving the reasoning budget needed for hard ones.

Existing efficiency approaches intervene at two stages: decoding-time controls (such as budget forcing, reflection-token suppression, or confidence-based early exit) monitor generation step by step or paragraph by paragraph during inference \citep{muennighoff2025s1,wang2025nowait,yang2025deer}, whereas length-penalized reinforcement learning relies on answer verifiers and costly online policy rollouts \citep{arora2025training}. This paper asks a more direct question: \textbf{can a single static weight edit before deployment allow a model, with no external runtime intervention, to autonomously decide when to stop thinking based on the problem and its ongoing reasoning trace?}

This question builds on recent insights into the initial geometry of reasoning RL. \emph{Steepest Paths First} \citep{lin2026steepest} showed that a base model already encodes long-reasoning modes along a handful of leading directions of the label-free trajectory empirical Fisher matrix, and moving along these sensitive directions unlocks deep reasoning. For models that already possess strong long-reasoning capabilities---scaling from tens to hundreds of billions of parameters---the dual question naturally arises: can the same geometric framework identify low-dimensional directions governing \emph{when to stop}, selectively trimming redundant verification while keeping multi-step derivations intact?

\begin{figure}[t]
  \centering
  \includegraphics[width=\linewidth]{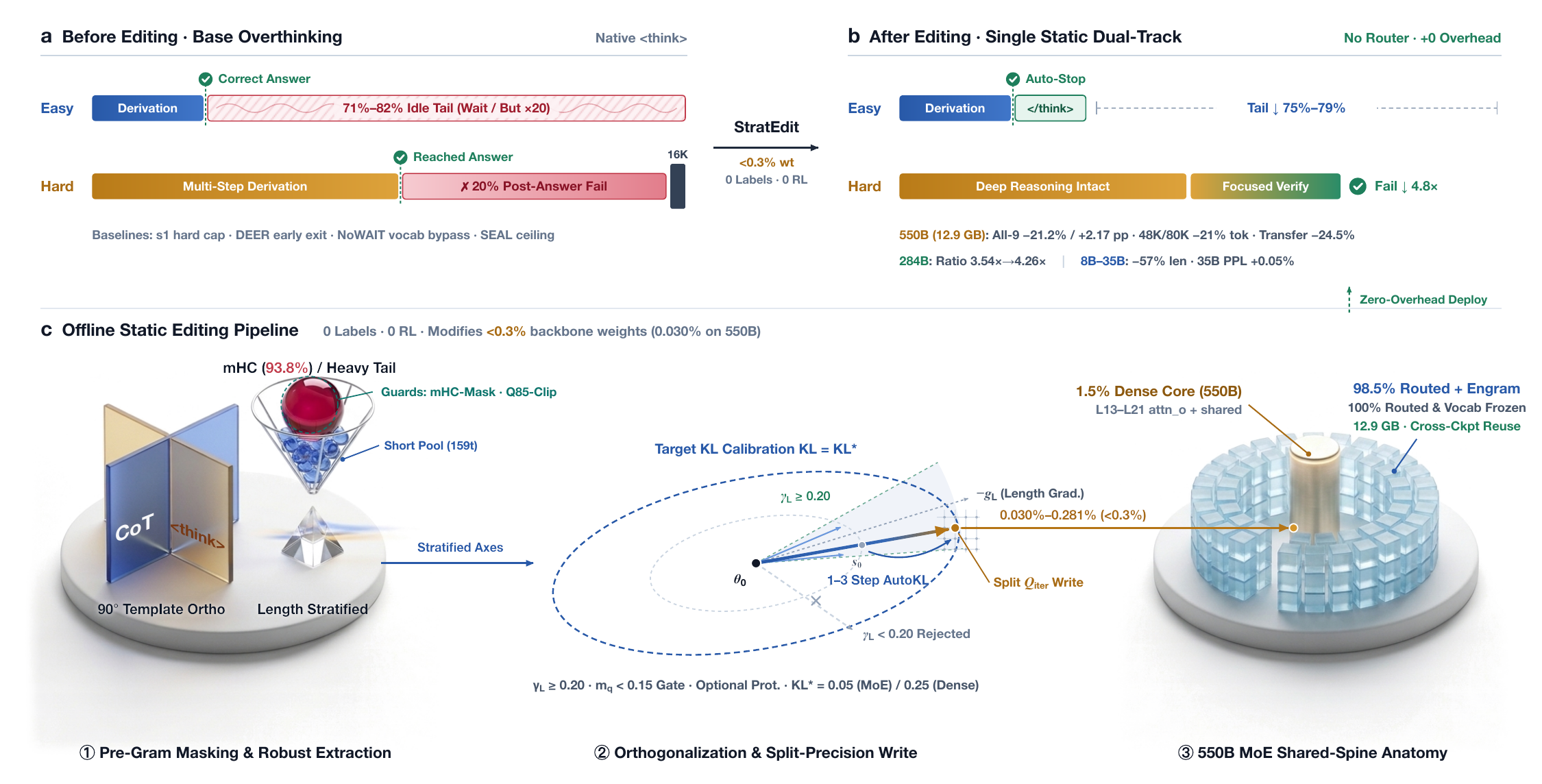}
  \caption{\textbf{StratEdit overview: a single static edit modifying $<0.3\%$ of weights induces difficulty-adaptive stopping.}
  (a)~Before editing, easy problems spend 71\%--82\% of thinking tokens on post-answer verification, while $\approx 20\%$ of hard problems fail after reaching a correct answer due to truncation or self-overturning.
  (b)~After writing one sparse static delta, the same model cuts 75\%--79\% of easy post-answer idle tails with zero inference overhead while preserving deep reasoning on hard problems (284B hard/easy length ratio $3.54\times \to 4.26\times$; 550B All-9 $-21.2\%$ / $+2.17$\,pp, 48K/80K $-21\%$ tokens, and zero-shot transfer to \texttt{DeepSeek-V4.1-Flash-1214} $-24.5\%$ / $+0.83$\,pp).
  (c)~Offline three-step pipeline: \textcircled{1}~length stratification under the native \thinktag{} template (orthogonal to standard CoT) with pre-Gram \texttt{mHC} masking and \texttt{Q85-Clip} tail clipping (\S\ref{sec:method_strat}, \S\ref{sec:scaling_guards}); \textcircled{2}~spectral gating (optional long-chain protection), AutoKL calibration, and split-precision writing (\S\ref{sec:method_spec}--\S\ref{sec:method_calib}, \S\ref{sec:scaling_split}); \textcircled{3}~freezing all routed experts on 550B to update only the 1.5\% shared dense core and export a 12.9\,GB delta (\S\ref{sec:scaling_spine}).}
  \label{fig:overview}
\end{figure}

We propose \textbf{StratEdit}, an offline three-step static weight-editing framework that identifies and writes stopping directions into the model (Figure~\ref{fig:overview}c).
\textbf{First, robust stratified signal extraction (\textcircled{1})}: sampling under the model's native \thinktag{} template (whose length direction is nearly orthogonal to standard non-thinking CoT, leaving non-thinking QA intact), we stratify problems by response length to isolate queries that typically admit concise answers and compare length variations across multiple samples of the same problem, removing prompt confounders to expose length-coupled parameters. Prior to spectral extraction, we mask ultra-high-curvature hyper-connection scalars (\texttt{mHC}, which scale entire residual streams) and downweight heavy-tail looping trajectories so no single parameter or outlier dominates (\S\ref{sec:method_strat}, \S\ref{sec:scaling_guards}).
\textbf{Second, spectral selection, calibration, and split-precision writing (\textcircled{2})}: empirical Fisher spectral filtering extracts cross-problem directions strongly coupled to response length; on low-truncation models (8B, 284B), we orthogonalize compression axes against a long-derivation protection axis to safeguard hard problems. Offline calibration automatically sets edit magnitude to keep token-level forward KL within a tight target, and split-precision iterative writing locks sensitive FP32 layers to exact target coordinates while compensating BF16 half-ULP rounding solely within BF16 weights (\S\ref{sec:method_spec}--\S\ref{sec:method_calib}, \S\ref{sec:scaling_split}).
\textbf{Third, shared-spine deployment for frontier MoE architectures (\textcircled{3})}: because stopping directions reside in the shared dense backbone, StratEdit freezes all routed experts on 284B and 550B MoE models, updates only a tiny fraction of shared-spine weights, and exports a single dense weight delta (12.9\,GB on 550B) applied once before serving with zero inference overhead (Figure~\ref{fig:overview}a--b, \S\ref{sec:scaling_spine}).

We validate StratEdit across four primary models spanning 8B dense to 550B sparse MoE. In particular, on the 550B model \texttt{DeepSeek-V4.1-Flash-0910} \citep{deepseek2026v4}, a single Fisher principal axis extracted from short responses averaging just 159 tokens modifies only 0.030\% of backbone weights (a single 12.9\,GB dense delta file), which we evaluate across three progressively stringent regimes without any task- or budget-specific retuning. First, on nine cross-domain benchmarks, mean output drops by 21.2\% while accuracy rises by 2.17 percentage points as previously truncated responses complete within budget. Second, on eight long-reasoning Olympiad and scientific benchmarks, the same delta boosts in-budget correct delivery across 4K--24K caps (up to $+11.84$ percentage points) and still saves roughly one-fifth of tokens at 48K and 80K wide budgets at parity accuracy. Third, adding the 0910 delta zero-shot onto the subsequent checkpoint \texttt{DeepSeek-V4.1-Flash-1214} further reduces output by 24.5\% and improves accuracy by 0.83 percentage points over the 1214 base.

Our main contributions are threefold:
\begin{enumerate}
  \item \textbf{Selective stopping via a single static weight delta.} One fixed weight edit causes the same model to terminate earlier on easy problems while retaining a higher fraction of reasoning length on hard ones; on 8B and 35B, saved tokens come overwhelmingly from post-answer verification.
  \item \textbf{The StratEdit framework scaling to 550B.} StratEdit projects within-problem length gradients onto cross-problem empirical Fisher principal axes and calibrates edit strength offline via forward KL. On 284B and 550B MoE models, freezing all routed experts and editing only the shared dense spine suffices to regulate thinking length.
  \item \textbf{Short-to-long generalization and cross-checkpoint reuse.} A single direction extracted from 159-token short answers reliably governs reasoning chains spanning tens of thousands of tokens (up to 80K), and transfers zero-shot across substantial post-training weight drift to a later checkpoint.
\end{enumerate}

%% file: sections/02_formulation.tex
\section{Background and Formulation}
\label{sec:formulation}

\subsection{Objectives of Selective Compression}
\label{sec:form_obj}

Given base weights $\theta_0 \in \mathbb{R}^P$ and an unlabeled extraction prompt pool $D_{\mathrm{ext}}$, a static editing algorithm produces a single fixed weight delta $\Delta\theta \in \mathbb{R}^P$. At deployment, all inputs are served by the edited model $\theta' = \theta_0 + \Delta\theta$ using the original decoding pipeline, introducing no external difficulty router or early-exit heuristic.

Alongside relative mean output token change $\Delta\mathrm{Len}$ (including both the thinking segment and the final answer, excluding the prompt) and accuracy, we measure difficulty-adaptive compute allocation via the \textbf{hard-to-easy length ratio}
\begin{equation}
  D = \frac{\bar{L}_H}{\bar{L}_E},
  \label{eq:ratio_d}
\end{equation}
where $E$ and $H$ denote the easy and hard evaluation subsets. Under overall compression, $\Dratio > 1$ indicates that hard problems retain a higher share of their reasoning length than easy ones. Under hard token caps, we also report in-budget correct delivery $A(B) = \Pr(\text{finishes within } B \text{ and answers correctly})$ and truncation counts to distinguish faster correct completion from premature accuracy loss.

\subsection{Trajectory Scores and the Empirical Fisher}
\label{sec:form_fisher}

To locate length-coupled parameter directions without ground-truth answers, we sample $K_s$ independent full responses $y_{q,k} \sim \pi_{\theta_0}(\cdot \mid x_q)$ for each prompt $x_q$ in a stratified pool $\mathcal{S} \subset D_{\mathrm{ext}}$ under the model's native thinking template. Let the unnormalized sequence log-likelihood gradient (sequence score) be
\begin{equation}
  s_{q,k} = \nabla_\theta \log \pi_{\theta_0}(y_{q,k} \mid x_q) = \sum_{t=1}^{L(y_{q,k})} \nabla_\theta \log \pi_{\theta_0}(y_{q,k,t} \mid x_q, y_{q,k,<t}).
  \label{eq:score}
\end{equation}
Assigning nonnegative trajectory weights $w_{q,k} \in (0, 1]$ ($w_{q,k} \equiv 1$ for standard pools, or clipped per \S\ref{sec:scaling_guards} under heavy tails), we compute within-prompt weighted means $\bar{s}_q$ and $\bar{\ell}_q$ to obtain centered scores $\tilde{s}_{q,k} = s_{q,k} - \bar{s}_q$ and centered log-lengths $\tilde{\ell}_{q,k} = \log L(y_{q,k}) - \bar{\ell}_q$. With $N = |\mathcal{S}| K_s$, scaling both by $\sqrt{w_{q,k}/N}$ and stacking columns into $G \in \mathbb{R}^{P \times N}$ and entries into $z \in \mathbb{R}^N$ yields the \textbf{weighted centered empirical Fisher} $F$, the \textbf{length gradient} $\gL$, and the \textbf{length coupling} $\gamL(u)$ of any unit direction $u$:
\begin{equation}
  F = G G^\top, \qquad \gL = G z, \qquad \gamL(u) = \frac{|u^\top \gL|}{\|\gL\|_2}.
  \label{eq:fisher_gl}
\end{equation}
Within-prompt centering removes prompt-specific offsets shared across rollouts of the same question. In Eq.~\eqref{eq:fisher_gl}, $\gL$ aggregates the covariance between sequence scores and within-prompt response length, whereas $F$ captures the second-moment variance of sequence scores across parameters. A leading principal axis of $F$ may reflect formatting shifts or outlier trajectories; $\gamL(u)$ quantifies how strongly that axis aligns with length variation.

\subsection{Separation of Direction and Magnitude}
\label{sec:form_sep}

Why does direction selection matter beyond step-size tuning? For small edits along a fixed unit direction $u$, the average token-level forward KL on both easy and hard subsets scales quadratically with the step radius $s$. Taking the ratio $\KLEH$ cancels the common step-size factor $s^2$ (Appendix~\ref{app:grad_kl}). If a direction perturbs hard problems more strongly than easy ones, shrinking $s$ attenuates both together without reversing their local relative impact. StratEdit therefore uses trajectory stratification and spectral selection to determine \emph{which} inputs are affected most, and offline full-vocabulary forward KL calibration to set the overall edit strength; realized selectivity during free generation is evaluated via $\Dratio$.

%% file: sections/03_method.tex
\section{StratEdit}
\label{sec:method}

Using the 550B model \texttt{DeepSeek-V4.1-Flash-0910} as our running example, this section details how StratEdit turns unlabeled self-sampled trajectories into a single static weight delta through behavioral stratification, Fisher spectral selection, optional long-derivation protection, and offline KL calibration (full pseudocode in Appendix~\ref{app:alg_pseudo}; per-model settings in Appendix~\ref{app:alg_models}).

\subsection{Behavioral Stratification Before Within-Prompt Comparison}
\label{sec:method_strat}

On the 550B base model, we sample 8 rollouts per prompt on 512 unlabeled math problems under the native thinking template. Sorting prompts by mean response length, we take the shortest quartile (128 prompts) and keep \emph{all} 1,024 rollouts of those prompts as the short-response extraction pool (\texttt{Short}), whose mean length is just \textbf{158.7 tokens} (excluding prompts; zero truncations).

Explicit reflection markers appear only 0.03 times per response on average in this pool. Where does the stopping signal come from when explicit reflection is nearly absent? The key is that \textbf{we select prompts that usually admit concise answers while retaining their longer rollouts}. Keeping only the shortest rollout per prompt would erase within-prompt length variation; Eq.~\eqref{eq:fisher_gl} directly exploits that variation.

Extraction stratification is defined independently of evaluation difficulty tiers. On all three MoE models (35B, 284B, and 550B), StratEdit stratifies entirely without labels using the model's own sampled output lengths. On the dense 8B model, where self-sampled long-pool protection concentrates excessively on \texttt{lm\_head}, extraction uses coarse \texttt{MATH} difficulty tiers (\texttt{L1--2} vs.\ \texttt{L4--5}) while still using zero ground-truth answers (Appendices~\ref{app:alg_pool} and~\ref{app:base_open}).

\subsection{Selecting Cross-Problem Length-Coupled Directions}
\label{sec:method_spec}

\textbf{The first-order gradient gives a shortening direction; Fisher spectral filtering chooses which components to keep.} Editing directly along $-\gL$ retains all components, including prompt-specific noise. StratEdit uses the empirical second moment $F = G G^\top$ of centered scores to select directions among the top three principal axes that are both strongly coupled to length and supported across many prompts.

Specifically, sorted in descending order of $\gamL$, we retain at most two principal axes satisfying $\gamL(u) \ge 0.20$ and maximum single-prompt energy share $m_q(u) < 0.15$ (Appendix~\ref{app:alg_pseudo}). The former measures alignment with the length gradient; the latter prevents any single prompt from dominating the axis.

Let $J$ be the retained index set. On a single compression pool, orienting each axis as $-\mathrm{sign}(u_j^\top \gL)\,u_j$ and weighting by $\gamL(u_j)$ equals projecting $-\gL$ onto the selected subspace. After normalization, direct-gradient and spectral directions are
\begin{equation}
  d_{\mathrm{direct}} = -\frac{\gL}{\|\gL\|_2}, \qquad
  d_{\mathrm{spec}} = -\frac{P_J \gL}{\|P_J \gL\|_2}, \qquad
  P_J = \sum_{j \in J} u_j u_j^\top.
  \label{eq:spec_proj}
\end{equation}
The fraction of length-gradient energy retained by the projection is $\sum_{j \in J} \gamL(u_j)^2$ (Appendix~\ref{app:grad_proj}); the higher this fraction, the closer $d_{\mathrm{spec}}$ is to $d_{\mathrm{direct}}$.

Under this rule, on 35B the top three axes have $\gamL = (0.079, 0.226, 0.247)$: $u_0$ is automatically rejected and $(u_1, u_2)$ retain 11.2\% of length-gradient energy ($\sum \gamL^2$), yet stripping away prompt-specific noise makes $(u_1, u_2)$ both shorter and more accurate than full $-\gL$ (\S\ref{sec:exp_where}). On the 550B \texttt{Short} pool, the top three axes have $\gamL = (0.900, 0.167, 0.026)$: only $u_0$ passes (with $m_q = 2.3\%$), capturing 81.0\% of full-parameter length-gradient energy in a single axis. Section~\ref{sec:mech_short} analyzes how source-pool choice shapes this concentration.

\subsection{Preserving Long Derivations}
\label{sec:method_prot}

Naively extracting a length direction from long responses and moving opposite to it suppresses multi-step derivations needed on hard problems. StratEdit instead extracts compression directions from short responses and offers two mechanisms to safeguard long derivations depending on base truncation behavior:
\begin{itemize}
  \item \textbf{Source isolation (no explicit protection axis).} When compression is extracted from a clean short-response pool, or when the base already exhibits high truncation on hard problems (as on 35B), the compression direction is already well decoupled from deep derivations; omitting an explicit lengthening component avoids pushing truncated hard problems back into the token ceiling. Both 35B and 550B use this mode.
  \item \textbf{Explicit long-derivation protection.} On natively low-truncation bases (8B and 284B), compression and long-derivation axes overlap more strongly. We extract the highest-$\gamL$ axis from the long-response pool, orient it toward preservation $d_{\mathrm{prot}} = +\mathrm{sign}(u^\top \gL)\,u$, orthogonalize the compression axes against $d_{\mathrm{prot}}$ via two-pass modified Gram--Schmidt, and combine them with protection weight $\bprot$. Both 8B and 284B enable explicit protection; \S\ref{sec:exp_284b} and Appendix~\ref{app:ds_284b} ablate $\bprot$ on 284B.
\end{itemize}

\subsection{Offline KL Calibration and Single-Shot Writing}
\label{sec:method_calib}

Given the unit edit direction (or orthonormal basis and normalized weights), only one scalar step radius $s > 0$ remains. We measure the actual token-level forward KL of candidate weights $\theta(s)$ on unlabeled calibration trajectories and update $s$ via the local quadratic scaling law until $\KL(s_t)$ falls within $\pm 5\%$ of the target $\KL^\ast$ (typically 1--3 steps):
\begin{equation}
  s_{t+1} = s_t \sqrt{\frac{\KL^\ast}{\KL(s_t)}}.
  \label{eq:autokl}
\end{equation}
For the 550B main model, we use only the leading Fisher axis $u_0$ of the \texttt{Short} pool with no explicit protection, calibrated offline to $\KL^\ast = 0.050$ (realized $0.0522$) on an independent four-domain 96-prompt calibration set (math, science, code, and instruction following). Once written, this single fixed delta is evaluated directly across all nine cross-domain benchmarks, 4K--80K long-reasoning budgets, and cross-checkpoint transfer (\S\ref{sec:exp_550b_reg}--\S\ref{sec:exp_transfer}) without any retuning. Strength and source-pool ablations appear in Appendices~\ref{app:ds_all9} and~\ref{app:ds_long}.

%% file: sections/04_scaling.tex
\section{Scaling StratEdit to Large MoE Models}
\label{sec:scaling}

Scaling static weight editing nearly two orders of magnitude from an 8B dense model to 284B and 550B sparse MoE models introduces three numerical challenges: architectural parameter imbalance, heavy-tail sampling outliers, and mixed-precision rounding distortion. StratEdit addresses all three with targeted safeguards.

\subsection{Editing the Shared Dense Spine}
\label{sec:scaling_spine}

Full-parameter analysis of the 35B hybrid MoE \texttt{Qwen3.5-35B-A3B} reveals a sharp architectural split: its 256 routed experts hold \textbf{92.9\%} of all backbone parameters yet absorb only \textbf{2.98\%} of executed edit energy, while over 97\% concentrates naturally in the small shared dense spine (attention projections, shared experts, and gated linear layers; Appendix~\ref{app:beh_params}).

Guided by this finding, we \textbf{explicitly freeze all routed experts} during writing on 284B \texttt{DeepSeek-V4.0-Flash} (256 experts, 97.4\% of parameters) and 550B \texttt{DeepSeek-V4.1-Flash} (384 experts, 98.5\% of backbone parameters). On 550B, we additionally freeze the external \texttt{Engram} memory table, token embeddings, and output head, restricting edits strictly to the 571 shared dense core tensors across 40 layers (Figure~\ref{fig:scaling}a). Full-parameter FP64 spectral anatomy confirms this choice: on the 550B \texttt{Short} leading axis, \texttt{attn\_o} (37.6\%) and \texttt{shared\_experts} (18.7\%) carry the dominant share, while all 384 routed experts combined account for 16.2\% and remain frozen. On 284B, freezing routed experts reduces the count of modified weights by $283\times$ (from 32.2B to $\approx 0.11$B) at matched policy KL.

\subsection{Preventing Single-Point Spectral Hijacking}
\label{sec:scaling_guards}

At frontier scale, two types of extreme components can hijack second-order statistics and must be guarded before eigendecomposition (Figure~\ref{fig:scaling}b):
\begin{itemize}
  \item \textbf{Heavy-tail sample clipping (\texttt{Q85-Clip}).} Rare looping or ultra-long trajectories exhibit score norms orders of magnitude above typical responses; unclipped, a single outlier prompt can absorb $>90\%$ of leading-axis energy (91.1\% on unstratified 35B; 92.9\% on unclipped 550B \texttt{Mid-Refl}). We estimate centered score energy in a lightweight random-probe subspace and apply Huber-like clipping above the 85th percentile, $w = \min(1, \tau_{0.85}/\hat{e})$ (prompt-level on 35B, trajectory-level on 550B), paired with weighted within-prompt centering in Eq.~\eqref{eq:fisher_gl} to preserve positive semidefiniteness (Appendix~\ref{app:num_clip}). Clipping reduces maximum single-prompt share $m_q$ to 5.2\% on 550B \texttt{Mid-Refl} and 2.3\% on \texttt{Short}.
  \item \textbf{Pre-Gram masking of hyper-connections (\texttt{mHC-Mask}).} \texttt{DeepSeek-V4.0-Flash} and \texttt{V4.1-Flash} employ manifold-constrained hyper-connection scalars (\texttt{mHC}). Although \texttt{mHC} accounts for only 0.007\%--0.012\% of parameters, scaling entire residual streams gives it 2--3 orders of magnitude higher gradient curvature, hijacking 93.8\% of leading-axis energy on 550B if unmasked. We keep \texttt{mHC} intact during forward and hidden-state backward passes, zeroing only its parameter score channels \emph{prior} to forming the dual Gram matrix $G^\top G$. Because high-curvature rows rotate the dual eigenvectors, post-hoc zeroing cannot recover the core-subspace axis (Proposition~\ref{prop:mhc}, Appendix~\ref{app:num_mask}).
\end{itemize}

\subsection{Split-Precision Iterative Writing}
\label{sec:scaling_split}

Frontier MoE checkpoints store core projection matrices in BF16 alongside sensitive layers (norms, attention compression projections, routers) in FP32. In BF16 arithmetic, updates below half a unit in the last place (half-ULP) round to zero \citep{lin2026steepest}, attenuating the effective BF16 step. Compensating with a uniform global scalar---as in uniform-BF16 models---breaks the energy balance: unrounded FP32 layers absorb the full amplification (jumping from 6.5\% to 56.0\% of executed energy on 550B, an $8.7\times$ overdrive), distorting the realized edit direction and inverting difficulty selectivity.

StratEdit instead uses \textbf{split-precision iterative residual writing}: FP32 layers are locked to their exact target coordinates in one shot, while half-ULP rounding residuals are compensated iteratively solely within the BF16 editable subspace via its restricted Gram matrix, with routed experts and external tables frozen (Figure~\ref{fig:scaling}c; details in Appendix~\ref{app:num_split}). We distinguish three quantities: the continuous target direction, the editable dense core (571 shared tensors, 8.26B parameters or 1.50\% of 551.84B), and the weights whose values actually change after BF16 rounding---only \textbf{164.7M weights}, or \textbf{0.030\%} of the 551.84B backbone (Figure~\ref{fig:scaling}d). For zero-overhead serving without sparse indexing, the exported single-file patch stores the 571 dense core tensors in dense format at \textbf{12.9\,GB} (the 164.7M changed weights themselves occupy $\approx 0.33$\,GB), ready to load directly at serving startup.

\begin{figure}[t]
  \centering
  \includegraphics[width=\linewidth]{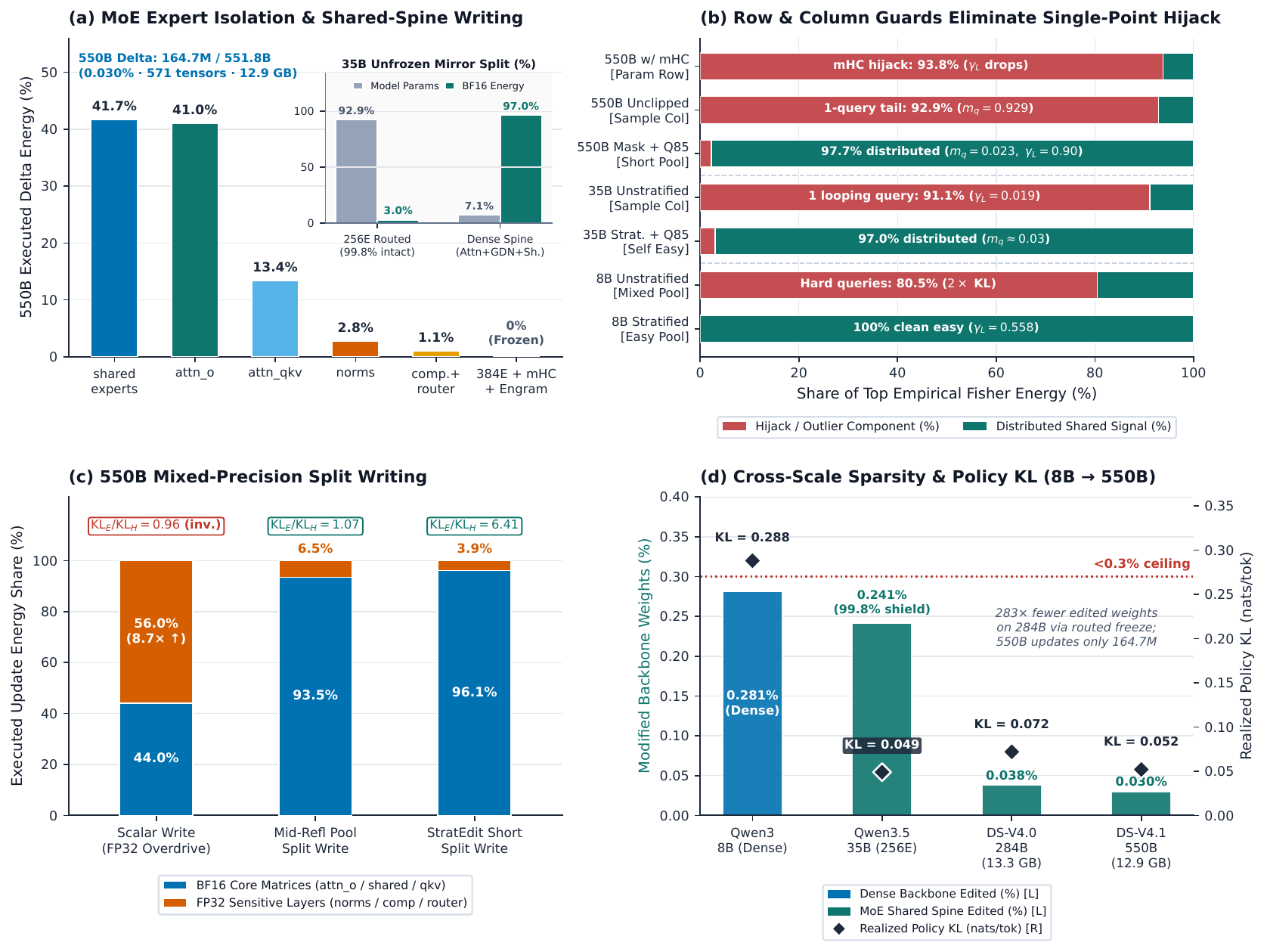}
  \caption{\textbf{Scaling StratEdit to 550B: MoE shared-spine isolation, row/column guards, split-precision writing, and cross-scale sparsity.}
  (a)~MoE expert isolation: even when unfrozen on 35B, 92.9\% routed-expert parameters absorb only 3.0\% of BF16 edit energy (inset); freezing all 384 routed experts and external modules on 550B concentrates the 12.9\,GB executed delta on \texttt{shared\_experts} (41.7\%), \texttt{attn\_o} (41.0\%), and \texttt{attn\_qkv} (13.4\%).
  (b)~Pre-Gram \texttt{mHC} masking (row) and \texttt{Q85-Clip} (column) eliminate single-point hijacking; on the 550B \texttt{Short} leading axis, no prompt contributes more than 2.3\% ($m_q = 0.023$, $\gamL = 0.90$).
  (c)~Split-precision writing eliminates the $8.7\times$ FP32 overdrive of scalar compensation and restores strong selectivity ($\KLEH = 6.41$).
  (d)~From 8B dense to 550B sparse MoE, modified backbone weights drop from 0.281\% to 0.030\% (164.7M weights, 12.9\,GB patch) while realized policy KL remains $\approx 0.05$ across MoE scales.}
  \label{fig:scaling}
\end{figure}

%% file: sections/05_experiments.tex
\section{Experimental Results}
\label{sec:experiments}

\subsection{Setup and Main Results}
\label{sec:exp_main}

\textbf{Extraction, calibration, and blind splits.} StratEdit requires no training or ground-truth answers: all four primary models extract edit directions solely from an unlabeled \textbf{512-prompt \texttt{MATH} extraction pool} via base self-sampling (label-free length stratification on 35B, 284B, and 550B; coarse difficulty stratification on 8B). For offline KL calibration, 8B, 35B, and 284B reuse their extraction trajectories, while 550B calibrates on an independent four-domain 96-prompt set (24 prompts each from math, science, code, and instruction following). All evaluations run on \textbf{blind test sets} deduplicated against the 512-prompt extraction pool, calibration set, and development controls by normalized prompt text (Appendix~\ref{app:eval}): both an independent in-domain blind split \texttt{MATH-512} (uniform 16K budget) and cross-domain out-of-distribution (OOD) suites---equal-weight averages of \texttt{GSM8K}, \texttt{K\&K}, and \texttt{MMLU-52} for 8B/35B/284B, and nine cross-domain benchmarks outside \texttt{MATH} (\texttt{HumanEval+}, \texttt{IFEval}, \texttt{GPQA-Diamond}, \texttt{SuperGPQA-Hard}, \texttt{AIME24}, \texttt{HMMT Feb 2025}, \texttt{Omni-MATH Hard}, \texttt{BRUMO 2025}, and \texttt{CMIMC 2025}) for 550B.

\begin{table}[t]
  \centering
  \caption{\textbf{Main results across four model scales (8B--550B)} on blind \texttt{MATH-512} and cross-domain benchmarks. Arrows show Base $\to$ StratEdit (improved accuracies in \textbf{bold}); modified-weight share counts backbone weights whose values actually change. OOD Avg.\ averages \texttt{GSM8K}, \texttt{K\&K}, and \texttt{MMLU-52}; All-9 lies outside \texttt{MATH}. Hard/easy length ratio $D$ uses official \texttt{MATH} tiers (\texttt{L4--5} vs.\ \texttt{L1--2}) and task-level splits for OOD (Appendix~\ref{app:eval}). On 35B \texttt{MATH-512}, we report the official $T=0.6$ setting ($+3.27$\,pp; $T=1.0$ yields $+10.06$\,pp, Table~\ref{tab:q35_temps}).}
  \label{tab:main}
  \small
  \setlength{\tabcolsep}{4pt}
  \resizebox{\linewidth}{!}{%
  \begin{tabular}{@{}llrrccrc@{}}
    \toprule
    \textbf{Model} & \textbf{Benchmark} & \textbf{Cap} & \textbf{Mod.\ Wt.} & \textbf{Mean Tokens} & \textbf{$\Delta$Len} & \textbf{Accuracy (\%)} & \textbf{Ratio $D$} \\
    \midrule
    \multirow{2}{*}{\textbf{Qwen3-8B}} & \texttt{MATH-512} & 16K & \multirow{2}{*}{0.281\%} & 4,485 $\to$ 1,918 & \textbf{$-$57.24\%} & 92.63 $\to$ 92.33 & 2.12$\times$ $\to$ \textbf{2.49$\times$} \\
     & OOD Avg.\ (3 tasks) & 8K &  & 2,612 $\to$ 1,287 & \textbf{$-$50.73\%} & 90.82 $\to$ \textbf{91.67} & 1.92$\times$ $\to$ \textbf{2.37$\times$} \\
    \midrule
    \multirow{2}{*}{\textbf{Qwen3.5-35B-A3B}} & \texttt{MATH-512} & 16K & \multirow{2}{*}{0.241\%} & 6,758 $\to$ 2,939 & \textbf{$-$56.51\%} & 89.79 $\to$ \textbf{93.07} & 1.52$\times$ $\to$ \textbf{2.36$\times$} \\
     & OOD Avg.\ (3 tasks) & 8K--16K &  & 5,463 $\to$ 2,586 & \textbf{$-$52.66\%} & 86.28 $\to$ \textbf{93.39} & 1.95$\times$ $\to$ \textbf{2.01$\times$} \\
    \midrule
    \multirow{2}{*}{\textbf{DS-V4.0-Flash (284B)}} & \texttt{MATH-512} & 16K & \multirow{2}{*}{0.038\%} & 1,180 $\to$ 922   & \textbf{$-$21.91\%} & 93.56 $\to$ \textbf{93.85} & 3.54$\times$ $\to$ \textbf{4.26$\times$} \\
     & OOD Avg.\ (3 tasks) & 8K--16K &  & 980 $\to$ 804     & \textbf{$-$17.93\%} & 95.15 $\to$ \textbf{95.34} & 3.32$\times$ $\to$ \textbf{4.32$\times$} \\
    \midrule
    \multirow{2}{*}{\textbf{DS-V4.1-Flash (550B)}} & \texttt{MATH-512} & 16K & \multirow{2}{*}{0.030\%} & 712 $\to$ 477     & \textbf{$-$33.00\%} & 94.53 $\to$ \textbf{94.82} & 3.09$\times$ $\to$ 2.95$\times$ \\
     & All-9 Benchmarks (OOD) & 8K--24K &  & 5,546 $\to$ 4,373 & \textbf{$-$21.15\%} & 76.95 $\to$ \textbf{79.12} & 3.14$\times$ $\to$ \textbf{3.83$\times$} \\
    \bottomrule
  \end{tabular}%
  }
\end{table}

Table~\ref{tab:main} reveals a consistent pattern across two orders of magnitude in model scale. First, from 8B to 550B, the fraction of modified backbone weights drops by nearly an order of magnitude (\textbf{0.281\% $\to$ 0.030\%}), while all four models achieve substantial OOD compression (17.9\%--52.7\%), uniform OOD accuracy gains, and wider hard-to-easy length ratios $D$. Second, on \texttt{MATH-512}, 8B, 35B, and 284B shorten outputs while widening $D$; for 550B, \texttt{MATH-512} already lies in a light-reasoning regime (712 base tokens, 94.53\% accuracy), so the full set compresses uniformly by one-third with higher accuracy, whereas difficulty selectivity emerges clearly across the wider All-9 benchmark suite ($D$: $3.14\times \to 3.83\times$). The same 550B delta saves $\approx 21\%$ of tokens at 48K and 80K wide budgets with parity accuracy (\S\ref{sec:exp_550b_long}).

\subsection{Where Is Computation Saved on 8B and 35B?}
\label{sec:exp_where}

Segment-by-segment dissection of 8B and 35B traces explains how StratEdit compresses aggressively without hurting accuracy: \textbf{saved tokens come almost entirely from redundant post-answer verification rather than the initial derivation.} At matched sampling temperature ($T=1.0$), on solved easy problems, thinking tokens generated \emph{after} the first correct answer drop by \textbf{79\%} on 8B and \textbf{75\%} on 35B (Figure~\ref{fig:where_saved}a), with mean backtracks on 8B plunging from 19.9 to 3.7.

This ``trim post-answer idle tails, preserve derivation'' behavior produces distinct payoff profiles on the two models. On \texttt{Qwen3-8B}, matched at the exact same 57.2\% reduction, StratEdit preserves base accuracy (92.3\% vs.\ 92.6\%), whereas budget forcing (\texttt{s1}) drops to 87.8\%---a 4.5\,pp gap (Figure~\ref{fig:where_saved}b, Table~\ref{tab:q8b_baselines}). On \texttt{Qwen3.5-35B-A3B}, where the base truncates more frequently, a 56.5\% reduction cuts 16K truncations from 9.42\% to 2.15\%, rescuing truncated solutions and boosting accuracy by \textbf{3.27 percentage points} to 93.07\% (both temperatures in Appendix~\ref{app:base_open}). Although the two Fisher axes selected on 35B (\S\ref{sec:method_spec}) retain only 11.2\% of length-gradient energy, filtering high-dimensional prompt noise lets them outperform full $-\gL$ editing by 1.76\,pp on the dev split while compressing further (Table~\ref{tab:q35_dev}; full baselines in Appendix~\ref{app:baselines}).

\subsection{Low-Truncation Selectivity on 284B}
\label{sec:exp_284b}

While 35B's accuracy gain benefits partly from truncation rescue, StratEdit still delivers net gains when the base almost never hits the token cap. On 284B \texttt{DeepSeek-V4.0-Flash}, only 11 of 2,048 base \texttt{MATH-512} responses hit 16K (0.54\%). Even there, StratEdit shortens outputs by \textbf{21.9\%}, raises accuracy from 93.56\% to 93.85\%, and nearly halves post-answer self-overturning errors (24 $\to$ 14).

\begin{figure}[t]
  \centering
  \includegraphics[width=\linewidth]{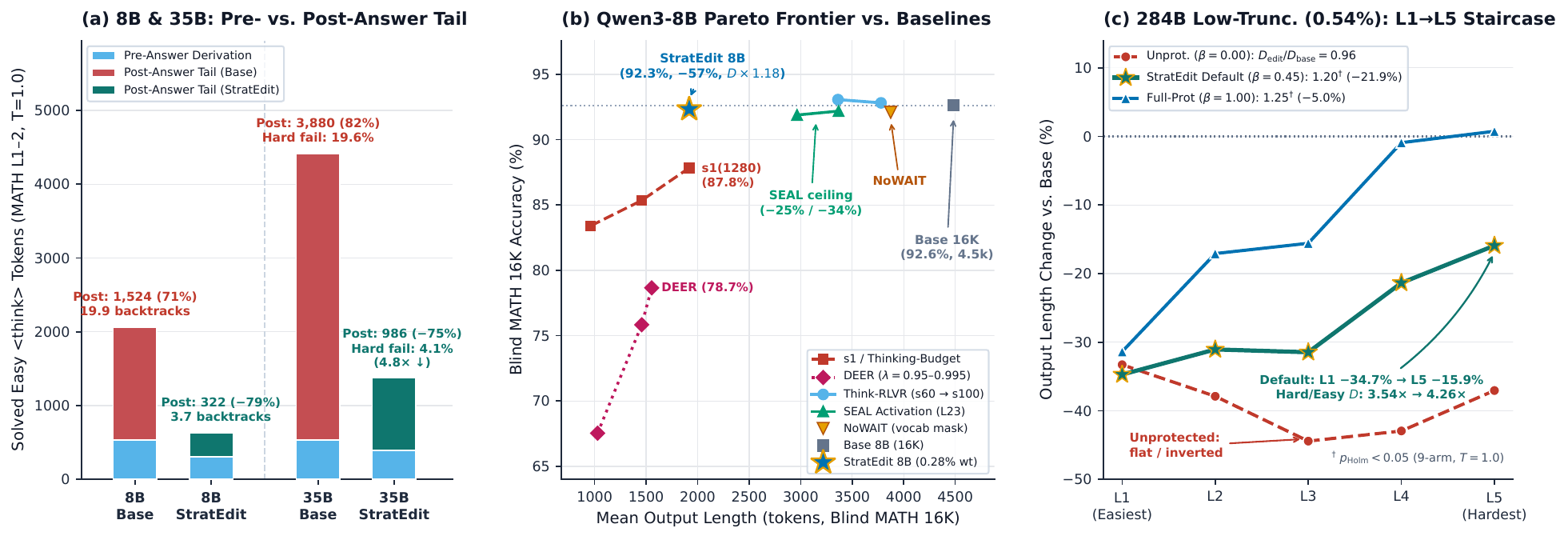}
  \caption{\textbf{Where is computation saved?}
  (a)~Pre- vs.\ post-first-correct-answer \thinktag{} tokens on solved easy problems (\texttt{MATH L1--2}, $T=1.0$) for 8B and 35B: initial derivation is preserved while post-answer verification drops by 79\% (backtracks $19.9 \to 3.7$) and 75\% (strict-match hard post-answer failure rate drops $19.6\% \to 4.1\%$, a $4.8\times$ reduction; Appendix~\ref{app:beh_tail}).
  (b)~\texttt{Qwen3-8B} blind \texttt{MATH 16K} length--accuracy Pareto frontier: \StratEdit{} occupies the upper-left frontier, outperforming \texttt{s1}, \texttt{DEER}, \texttt{NoWAIT}, \texttt{SEAL}, and \texttt{Think-RLVR} (see Appendix~\ref{app:base_rl} for online length-penalized RL).
  (c)~Difficulty staircase (\texttt{L1 $\to$ L5}) on low-truncation 284B (0.54\% base truncation, $T=1.0$): explicit protection ($\bprot$) tilts the length-change profile from flat/inverted ($\bprot=0$) into a positive staircase ($\Dratio$ compares \texttt{L4--5} vs.\ \texttt{L1--2}; $^\dagger$ passes 9-arm Holm correction, Table~\ref{tab:ds284_main}).}
  \label{fig:where_saved}
\end{figure}

In this low-truncation regime, explicit long-derivation protection acts as a precise difficulty valve (Figure~\ref{fig:where_saved}c, Table~\ref{tab:ds284_main}). At matched policy KL, enabling protection cuts hard-problem shortening by more than half ($39.2\% \to 17.9\%$) while still removing nearly a third of easy-problem output (31.8\%), shifting $\Dratio$ from slight inversion (0.963) to strong positive selectivity (\textbf{1.204}, widening $D$ from $3.54\times$ to $4.26\times$). Raising $\bprot$ from $0.45$ to $1.00$ lifts the entire \texttt{L1--L5} profile upward, trading overall token savings ($-21.9\% \to -5.0\%$) for near-complete hard-tier preservation ($\Dratio = 1.253$), placing $\bprot = 0.45$ at the sweet spot. This selectivity carries across all OOD benchmarks: concise factual QA compresses sharply (\texttt{MMLU-52} $-36.2\%$, \texttt{GSM8K} $-23.1\%$), whereas multi-step logical deduction \texttt{K\&K} shortens gently ($-10.2\%$), yielding cross-task $\Dratio = \mathbf{1.30}$ and uniform accuracy gains (Table~\ref{tab:main} and Table~\ref{tab:ds284_ood}).

\subsection{550B Cross-Domain Benchmarks and External Baselines}
\label{sec:exp_550b_reg}

\begin{figure}[t]
  \centering
  \includegraphics[width=\linewidth]{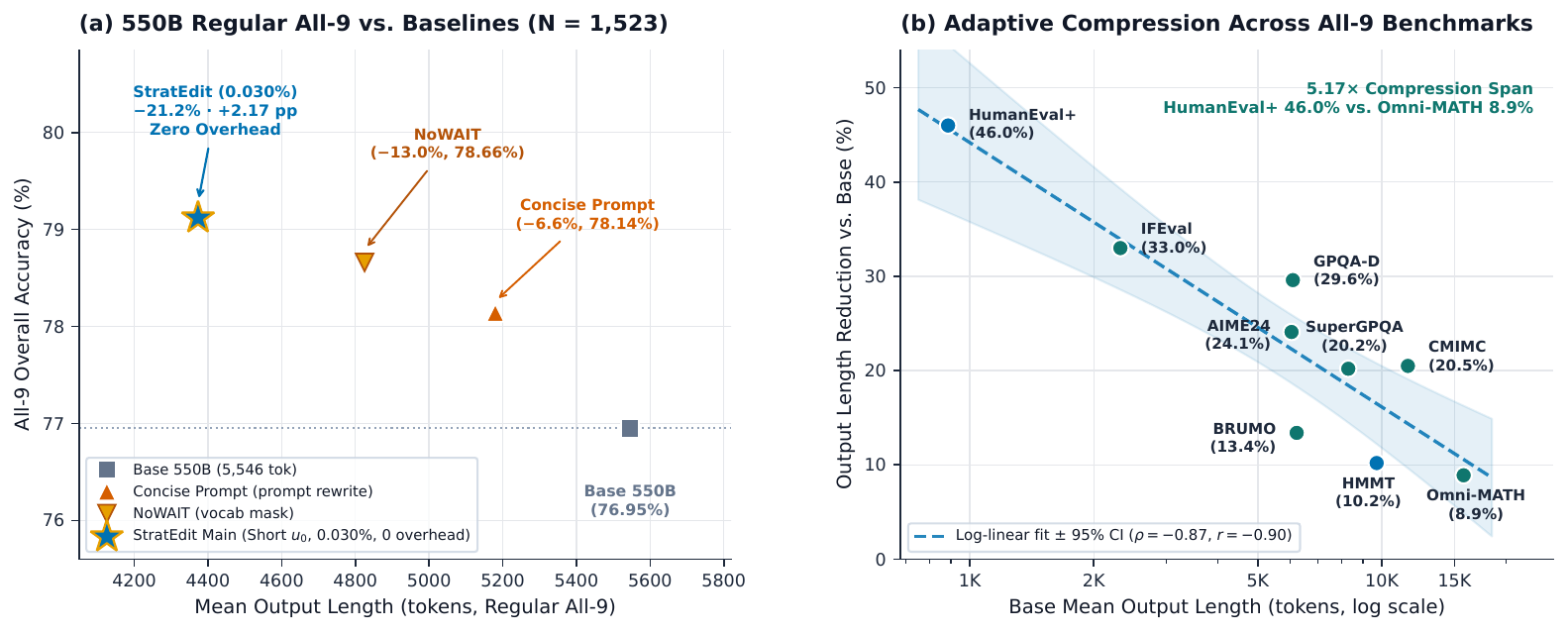}
  \caption{\textbf{550B All-9 cross-domain benchmarks (1,523 pairs): external baselines and adaptive cross-task compression.}
  (a)~All-9 Pareto comparison: \StratEdit{} leads \texttt{Concise Prompt} and \texttt{NoWAIT} on both length reduction and accuracy with zero inference overhead (Table~\ref{tab:all9}).
  (b)~Relative length reduction vs.\ log base output length across all nine benchmarks: log-linear fit with 95\% CI ($\rho = -0.87$, $r = -0.90$), spanning $5.17\times$ from \texttt{HumanEval+} (46.0\%) to \texttt{Omni-MATH Hard} (8.9\%).}
  \label{fig:550b_all9}
\end{figure}

On 550B \texttt{DeepSeek-V4.1-Flash-0910}, using only the single Fisher axis extracted from 159-token short answers (0.030\% modified backbone weights), StratEdit outperforms external inference-time baselines across all nine cross-domain benchmarks outside \texttt{MATH} (8K--24K caps, 1,333 prompts, 1,523 paired rollouts) with zero inference overhead (Table~\ref{tab:all9} and Figure~\ref{fig:550b_all9}a).

\begin{table}[h]
  \centering
  \caption{\textbf{550B All-9 cross-domain benchmarks} (8K--24K task caps, 1,523 paired rollouts).}
  \label{tab:all9}
  \small
  \begin{tabular}{@{}lccc@{}}
    \toprule
    \textbf{Method} & \textbf{Inference Overhead} & \textbf{Accuracy (\%)} & \textbf{Mean Output $\Delta$Len} \\
    \midrule
    Base & None & 76.95 & --- \\
    \texttt{Concise Prompt} & Prompt rewrite & 78.14 & $-6.6\%$ \\
    \texttt{NoWAIT} (reflection mask) & Vocab mask & 78.66 & $-13.0\%$ \\
    \textbf{StratEdit} & \textbf{None} & \textbf{79.12} & \textbf{$-21.2\%$} \\
    \bottomrule
  \end{tabular}
\end{table}

StratEdit shortens average outputs by \textbf{21.2\%} while lifting overall accuracy by \textbf{2.17 percentage points} ($p_q < 0.01$), leading on both efficiency and accuracy. By contrast, \texttt{Concise Prompt} achieves only $-6.6\%$; \texttt{NoWAIT} \citep{wang2025nowait} stalls at $-13.0\%$ because the model paraphrases around banned reflection tokens, and vocabulary masking further degrades \texttt{IFEval} by 2.04\,pp. Across the nine benchmarks, relative compression follows a clean log-linear decay against base output length (Spearman $\rho = -0.87$, Pearson $r = -0.90$; Figure~\ref{fig:550b_all9}b), spanning \textbf{5.17$\times$} from concise coding (\texttt{HumanEval+}, 46.0\%) to 16K-long \texttt{Omni-MATH Hard} (8.9\%; per-task details and source-pool ablations in Appendix~\ref{app:ds_all9}). Because \StratEdit{} trims bounded post-answer verification rather than active derivation (\S\ref{sec:mech_gating}), absolute token savings level off on deep reasoning tasks while relative compression scales naturally with task brevity.

\subsection{From 159-Token Short Answers to 80K Long Reasoning}
\label{sec:exp_550b_long}

We evaluate the exact same 550B weight delta---with zero re-extraction or recalibration---across the full 4K--80K budget spectrum on eight demanding long-reasoning benchmarks (\texttt{SuperGPQA-Hard}, \texttt{GPQA-Diamond}, \texttt{Omni-MATH Hard}, \texttt{Beyond-AIME}, \texttt{AIME25}, \texttt{HMMT Feb 2025}, \texttt{BRUMO 2025}, and \texttt{CMIMC 2025}; 728 prompts, 1,638 paired rollouts).

\begin{figure}[t]
  \centering
  \includegraphics[width=\linewidth]{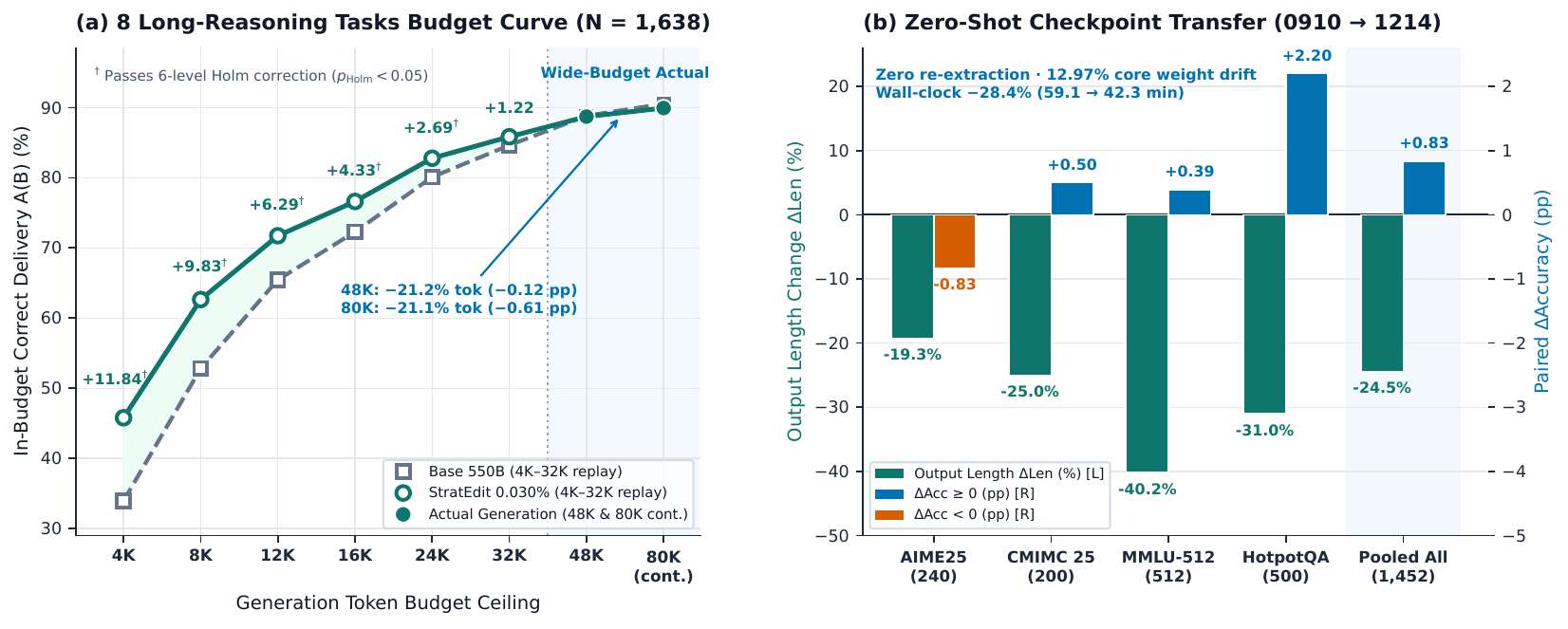}
  \caption{\textbf{550B unified 12.9\,GB delta across 4K--80K long-reasoning budgets and zero-shot checkpoint transfer.}
  (a)~Budget--delivery curve across eight long-reasoning tasks (1,638 pairs): 4K--32K replay from 48K traces (first five levels pass 6-level Holm correction); filled points show actual 48K generation and 80K continuation ($\approx 21\%$ token savings at parity accuracy, Table~\ref{tab:long80k}).
  (b)~Zero-shot transfer of the 0910 delta onto \texttt{DeepSeek-V4.1-Flash-1214} (1,452 pairs, Table~\ref{tab:transfer_detail}): consistent shortening across all four tasks, $+0.83$\,pp overall accuracy, and 28.4\% wall-clock speedup.}
  \label{fig:550b_long}
\end{figure}

\textbf{Under tight budgets, saved tokens translate directly into higher in-budget delivery.} Replaying 48K trajectories at 4K--32K ceilings shows that tighter budgets yield larger accuracy gains: $+11.84$\,pp at 4K (33.94\% $\to$ 45.79\%) and statistically significant gains through 24K ($+2.69$\,pp, Figure~\ref{fig:550b_long}a).

\textbf{Under wide budgets where truncation nearly vanishes, StratEdit delivers pure compute savings at parity accuracy.} At 48K, StratEdit matches base accuracy while generating $\approx \mathbf{2{,}500}$ fewer tokens per response (11,855 $\to$ 9,346, $-21.16\%$). Continuing every 48K-truncated trace losslessly to 80K (base truncation down to 2.1\%) still saves 21.05\% of tokens with a paired accuracy 95\% CI spanning zero (Table~\ref{tab:long80k}). Thus StratEdit trims redundancy stably across two orders of magnitude in reasoning length rather than sacrificing hard-problem ceilings.

\begin{table}[h]
  \centering
  \caption{\textbf{550B wide-budget token savings and paired accuracy} across eight long-reasoning benchmarks (1,638 pairs).}
  \label{tab:long80k}
  \small
  \resizebox{\linewidth}{!}{%
  \begin{tabular}{@{}cccccc@{}}
    \toprule
    \textbf{Budget} & \textbf{Base Acc.} & \textbf{StratEdit Acc.} & \textbf{Paired $\Delta$Acc [95\% CI] (pp)} & \textbf{Token Red.} & \textbf{Trunc.\ (Base / Edit)} \\
    \midrule
    \textbf{48K} & 88.83\% & 88.71\% & $-0.12\;[-1.47,\;+1.22]$ & \textbf{21.16\%} & 77 / 64 \\
    \textbf{80K} & 90.54\% & 89.93\% & $-0.61\;[-1.83,\;+0.59]$ & \textbf{21.05\%} & 35 / 29 \\
    \bottomrule
  \end{tabular}%
  }
\end{table}

\subsection{Zero-Shot Cross-Checkpoint Transfer: 0910 $\to$ 1214}
\label{sec:exp_transfer}

If StratEdit captures an intrinsic stopping circuit, the extracted delta should survive subsequent training updates. We test this on the homologous later checkpoint \texttt{DeepSeek-V4.1-Flash-1214}, whose 571 shared dense core tensors have drifted by \textbf{12.97\%} in relative norm from 0910 (16.30\% in shared experts, 12.6\%--13.0\% in attention projections) and whose own math outputs are already substantially shorter.

We add the \textbf{12.9\,GB 0910 delta} directly onto the 1214 base with zero re-extraction and zero recalibration:
\begin{equation}
  \theta'_{1214} = \theta_{1214} + \Delta\theta_{0910}.
  \label{eq:transfer}
\end{equation}
Across \textbf{1,452 paired rollouts} spanning competition math (\texttt{AIME25}, \texttt{CMIMC 2025}; 440 pairs) and OOD QA (\texttt{MMLU-512}, \texttt{HotpotQA-500}; 1,012 pairs; Table~\ref{tab:transfer} and Figure~\ref{fig:550b_long}b, details in Appendix~\ref{app:ds_transfer}), reusing the 0910 delta shortens 1214 outputs by another \textbf{24.5\%}, cuts end-to-end wall-clock runtime by \textbf{28.4\%}, and raises accuracy by \textbf{0.83 percentage points} ($-22.5\%$ at parity on math; $-38.3\%$ and $+1.28$\,pp on OOD).

\begin{table}[h]
  \centering
  \caption{\textbf{Zero-shot transfer to \texttt{DeepSeek-V4.1-Flash-1214}} (1,452 paired rollouts).}
  \label{tab:transfer}
  \small
  \begin{tabular}{@{}lccc@{}}
    \toprule
    \textbf{Metric} & \textbf{1214 Base} & \textbf{1214 Base + 0910 Delta} & \textbf{Change} \\
    \midrule
    Mean output tokens & 2,051 & \textbf{1,550} & \textbf{$-24.5\%$} \\
    Accuracy & 80.51\% & \textbf{81.34\%} & $+0.83$\,pp,\; 95\% CI $[-0.20,\;+1.90]$ \\
    \bottomrule
  \end{tabular}
\end{table}

%% file: sections/06_mechanisms.tex
\section{Understanding Adaptive Stopping}
\label{sec:mechanisms}

Difficulty-adaptive stopping from a single static edit rests on three linked mechanisms: stopping control resides in a shared mid-layer backbone circuit outside frozen routed experts (\S\ref{sec:mech_circuit}); a fixed delta acts as a state-dependent soft gate via local gradient inner products, fundamentally distinct from global output-layer thresholding (\S\ref{sec:mech_gating}); and this stopping signal is already cleanest in very short responses and nearly orthogonal to deep-reasoning directions (\S\ref{sec:mech_short}).

\subsection{Which Parameters Carry the Stopping Direction?}
\label{sec:mech_circuit}

Parameter-energy anatomy shows that ``when to stop thinking'' is not a domain-specific skill locked inside routed experts, but a cross-domain control circuit hosted in the mid-layer shared spine. On the 550B \texttt{Short} leading axis, over half of total energy concentrates in mid-layers \texttt{L13--L21} (\textbf{56.8\%}), heavily focused in attention output projections \texttt{attn\_o} (\textbf{37.6\%}) and \texttt{shared\_experts} (\textbf{18.7\%}) (Figure~\ref{fig:mech}a). The axis extracted from a disjoint reflection pool converges to the same \texttt{L13--L21} layers and module mix (Appendix~\ref{app:beh_params}). Because stopping lives in the shared spine rather than the 384 domain-specialized routed experts, StratEdit regulates reasoning length with all routed experts frozen---preserving domain knowledge and enabling OOD and cross-checkpoint generalization (\S\ref{sec:exp_transfer}).

\subsection{Why Does One Static Delta Respond Differently Across Prefixes?}
\label{sec:mech_gating}

Although $\Delta\theta$ is fixed, its first-order shift on the log-probability of emitting \closethink{} given prompt $x$ and reasoning prefix $h$ is governed by the inner product with the local parameter gradient:
\begin{equation}
  \Delta \log p_{\mathrm{stop}}(x, h) \approx \nabla_\theta \log p_{\mathrm{stop}}(x, h)^\top \Delta\theta.
  \label{eq:soft_gate}
\end{equation}
Because $\nabla_\theta \log p_{\mathrm{stop}}(x, h)$ varies continuously with internal reasoning state, a static $\Delta\theta$ acts as a \textbf{state-dependent soft gate}: amplifying stopping readiness once derivation converges while staying quiet during active multi-step deduction.

This soft gating is visible both at natural stop sites and mid-derivation. Probing base stop positions on 550B, the short-pool axis increases $\log p_{\mathrm{stop}}$ by \textbf{+0.206} on easy problems, \textbf{+0.125} on standard hard problems, and only \textbf{+0.050} on $>8$K Olympiad chains---a \textbf{4.1$\times$} easy-over-Olympiad ratio (Figure~\ref{fig:mech}b). Mid-derivation on 284B, explicit protection further suppresses the pre-stop \closethink{} push on hard prefixes from $+1.01$ down to $+0.17$, sparing active derivation while releasing stopping pressure after answers are reached.

This mechanism sharply separates StratEdit from output-layer \closethink{} thresholding. Directly shifting the \closethink{} logit (\texttt{StopBias}) or editing its \texttt{lm\_head} row (\texttt{StopWeight}) imposes a \textbf{state-independent global threshold}. Because $>99.5\%$ of normal thinking positions sit in deep suppression ($\log p(\closethink) \le -15$), global thresholds face a sharp cliff: mild biases barely move total length (550B $+12$ bias trims only 4.6\%), whereas biases strong enough to trigger early exit cut off unfinished derivations and spill them into the final-answer region---an \textbf{early-exit overflow cliff}. At $+16$ bias on 550B, thinking shrinks 78.5\% yet final-answer length explodes \textbf{23.4$\times$}, driving All-9 total length \emph{up} by \textbf{34.9\%} and dropping accuracy by \textbf{17.4\,pp}; the same overflow occurs on 8B, inflating final answers 2.4--3.1$\times$ and increasing total length by 10\%--16\% (Figure~\ref{fig:mech}c, Table~\ref{tab:stop_thresh}). Acting in the mid-layer shared spine, StratEdit lets internal reasoning state gate termination, tightening both thinking and final-answer segments smoothly.

\subsection{Why Can Short Responses Govern Long Reasoning?}
\label{sec:mech_short}

Intuitively, curbing verbose reflection might seem to require extracting directions from long, reflection-heavy traces. Geometric analysis on 550B reveals the opposite: \textbf{ultra-short responses with almost no explicit reflection markers yield a far purer stopping signal that is nearly orthogonal to deep problem-solving.}

First, short responses have much higher signal purity. Reflection-pool traces (mean 1,216 tokens) intertwine multi-path exploration with verification, diluting length covariance so that $u_0$ covers only \textbf{39.6\%} of dense-core length-gradient energy. By contrast, short-pool traces (mean 159 tokens) follow clean solution paths where within-prompt length variation reflects almost purely post-answer wrap-up, concentrating \textbf{81.9\%} of length-gradient energy in $u_0$ alone (Table~\ref{tab:550b_kl}). This also clarifies the role of Fisher spectral filtering: on clean short pools, $u_0$ and $-\gL$ are closely aligned, whereas on noisy reflection pools spectral filtering strips task noise and restores easy-problem selectivity (Table~\ref{tab:550b_short_vs_grad}).

\begin{figure}[t]
  \centering
  \includegraphics[width=\linewidth]{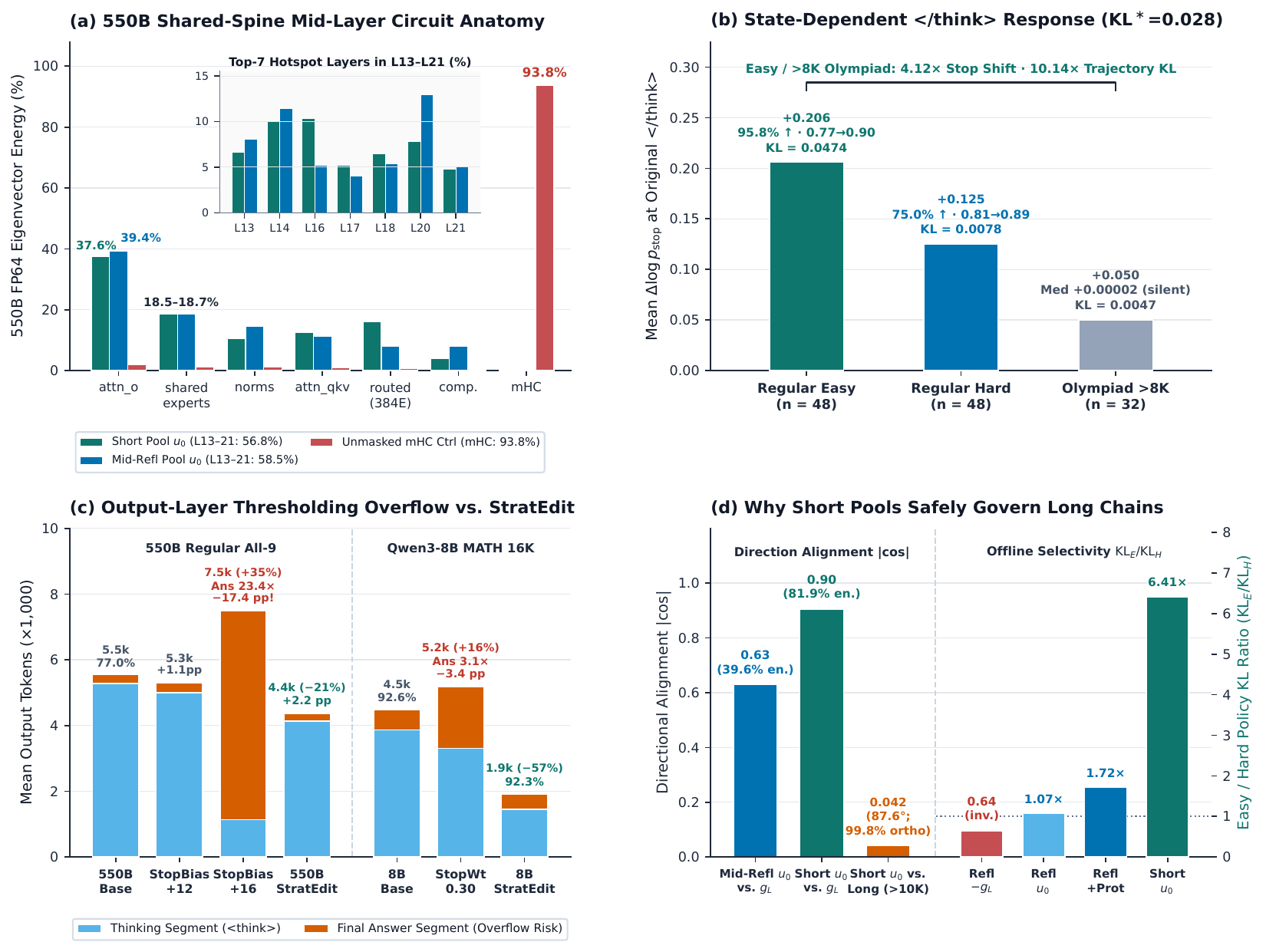}
  \caption{\textbf{From parameter direction to adaptive stopping behavior.}
  (a)~550B shared-spine mid-layer circuit anatomy: disjoint \texttt{Short} and \texttt{Mid-Refl} pools converge onto \texttt{attn\_o} (37.6\%--39.4\%), \texttt{shared\_experts} (18.5\%--18.7\%), and \texttt{L13--L21} (56.8\%--58.5\%; inset shows the top-7 hotspot layers), whereas unmasked \texttt{mHC} hijacks 93.8\%.
  (b)~State-dependent \closethink{} stop-site response (small-step ablation, $\KL^\ast = 0.028$): $4.12\times$ easy-over-Olympiad stop shift and $10.14\times$ trajectory KL ratio (Table~\ref{tab:stop_probe}).
  (c)~Output-layer thresholding (\texttt{StopBias}/\texttt{StopWeight}) vs.\ mid-layer \StratEdit{} across 8B and 550B (Table~\ref{tab:stop_thresh}): global thresholds trigger an overflow cliff (550B answer segment $23.4\times$, total length $+35\%$, $-17.4$\,pp; 8B answer $3.1\times$), whereas \StratEdit{} tightens both segments.
  (d)~Why short pools govern long chains (Table~\ref{tab:550b_kl}): \texttt{Short} $u_0$ aligns closely with $\gL$ ($|\cos| = 0.90$, 81.9\% energy vs.\ 0.63 / 39.6\% for \texttt{Mid-Refl}), is nearly orthogonal ($|\cos| = 0.042$, $87.6^\circ$) to the independent $>10$K Olympiad axis, and reaches offline selectivity $\KLEH = 6.41$.}
  \label{fig:mech}
\end{figure}

Second, this stopping direction is nearly orthogonal to deep reasoning. Extracting a long-chain principal axis from 256 independent Olympiad problems (mean $>10$K tokens) yields a full-parameter cosine of only \textbf{0.042} (angle \textbf{$87.6^\circ$}) with the short-pool axis (Figure~\ref{fig:mech}d). Because ``deepening derivation'' and ``controlling stopping margin'' occupy nearly orthogonal subspaces, a single direction from 159-token answers safely trims $\approx 21\%$ of redundancy at 48K and 80K budgets without eroding deep-reasoning accuracy (Table~\ref{tab:long80k}).

%% file: sections/07_related.tex
\section{Related Work}
\label{sec:related}

Controlling reasoning compute in LLMs spans three stages: inference-time decoding or activation intervention, training-time policy optimization, and pre-deployment static weight editing \citep{sui2025stop}.

\textbf{Decoding and activation intervention.} Inference-time methods leave weights unchanged and intervene dynamically during generation via budget forcing (\texttt{s1}) \citep{muennighoff2025s1}, skipping thinking blocks (\texttt{NoThinking}) \citep{ma2025nothinking}, suppressing reflection tokens (\texttt{NoWAIT}) \citep{wang2025nowait}, query-difficulty routing \citep{ding2024hybrid}, confidence-based early exit (\texttt{DEER}) \citep{yang2025deer}, or activation steering (\texttt{SEAL}) \citep{zou2023repe,panickssery2023steering,chen2025seal}. These methods require runtime probes, forward hooks, or vocabulary masks, and can suffer from steering ceilings or lexical circumvention. StratEdit moves control entirely offline, preserving native decoding and batch serving throughput.

\textbf{Efficiency-oriented RL training.} A second line adds length penalties or budget targets to RLVR and GRPO \citep{shao2024deepseekmath}, including \texttt{Kimi k1.5} \citep{kimi2025k15}, length-penalized RL \citep{arora2025training}, \texttt{L1} \citep{aggarwal2025l1}, \texttt{O1-Pruner} \citep{luo2025o1pruner}, \texttt{DAST} \citep{shen2025dast}, and \texttt{AdaptThink} \citep{zhang2025adaptthink}. These methods require ground-truth verifiers and expensive online rollouts, making tuning prohibitive on frontier MoEs; Appendix~\ref{app:base_rl} compares against online RL and analyzes variance-normalization collapse in unanchored length-penalized GRPO \citep{ge2026grpo}.

\textbf{Weight editing and Fisher geometry.} Task arithmetic and model merging \citep{ilharco2023task,yadav2023ties,yu2024dare,matena2022merging,wu2025merging} as well as knowledge localization and null-space editing \citep{meng2022locating,fang2025alphaedit} demonstrate direct behavioral control in weight space, grounded in natural gradients, Fisher geometry, and tangent-space theory \citep{amari1998natural,martens2015kfac,jacot2018ntk,ortiz2023tangent,zhang2026sparsity}. Unlike long-to-short merging that requires paired fine-tuned checkpoints, StratEdit extracts edit directions from a single base model's own rollouts. Building directly on \emph{Steepest Paths First} \citep{lin2026steepest} and our earlier 8B/35B study \emph{StratEdit v1} \citep{lin2026strateditv1}, this work establishes that the same Fisher geometry supports selective stopping up to 284B and 550B sparse MoEs, 80K long-reasoning budgets, and zero-shot cross-checkpoint reuse.

%% file: sections/08_conclusion.tex
\section{Conclusion and Future Directions}
\label{sec:conclusion}

This paper establishes a basic geometric fact about long chain-of-thought reasoning models: \textbf{``when to stop thinking'' does not require online reinforcement learning or runtime heuristics to patch after the fact; it is already encoded along a low-dimensional direction in the model's mid-layer shared spine, nearly orthogonal to deep problem-solving.} StratEdit exploits this structure using only label-free self-sampling, empirical Fisher spectral filtering, and offline KL calibration---without ground-truth answers, online RL, or inference overhead---to enable a single static weight edit to stop early on easy problems while preserving deep reasoning on hard ones.

This mechanism also scales favorably: from 8B dense models to 550B sparse MoEs, the fraction of modified backbone weights falls by nearly an order of magnitude ($0.281\% \to 0.030\%$). On frontier MoEs, freezing all routed experts and extracting a single direction from 159-token short answers stably governs complex reasoning up to 80K tokens and transfers zero-shot across substantial post-training weight drift to a later checkpoint.

\textbf{Scope and future work.} Mechanistically, unsupervised StratEdit regulates stopping margins atop existing reasoning competence by trimming post-answer redundancy; on under-saturated models (such as 0.6B), moving in the opposite direction along the same Fisher geometry to \emph{unlock} reasoning chains \citep{lin2026steepest} is appropriate, together forming a bidirectional picture of static reasoning-depth control. Sparse MoE architectures naturally isolate stopping circuits in the shared spine, mitigating dense-model interference with general language modeling. Extending low-dimensional Fisher static edits to cross-stage or cross-architecture transfer, as well as broader metacognitive controls such as self-correction and tool-calling timing, is a promising direction for future work.

%% file: sections/A_algorithm.tex
\section{From Prompt Pools to a Fixed Weight Delta}
\label{app:algorithm}

\subsection{Trajectory Pool Construction}
\label{app:alg_pool}

All extraction rollouts use each model's native \thinktag{} template and a uniform zero-shot prompt (\texttt{\{problem\}\textbackslash nSolve the problem step by step and put the final answer in \textbackslash boxed\{...\}.}, system prompt \texttt{You are a helpful assistant.}), with zero ground-truth answers. Models from 0.6B to 284B sample at $T=1.0$ with native length ceilings; 550B uses its official recommended setting ($T=0.6$, $\mathrm{top\_p}=0.95$).

\begin{itemize}
  \item \textbf{550B \texttt{DeepSeek-V4.1-Flash-0910}:} From a zero-overlap 512-prompt \texttt{MATH} pool, we sample 8 rollouts per prompt. Sorting prompts by mean response length, the shortest quartile (128 prompts $\times 8 = 1{,}024$ responses) forms the \textbf{short-response pool (\texttt{Short})}---mean output 158.7 tokens (242.0 with prompt), mean 0.03 reflection words, 0\% truncation. For source ablations, the \textbf{reflection pool (\texttt{Mid-Refl})} selects the shortest 128 disjoint prompts (0/128 overlap) with zero truncation and mean $\ge 1.0$ reflection words (128$\times$8, mean 1,216.0 tokens, 2.64 reflections). The \textbf{long protection pool (\texttt{Long})} takes the longest 128 prompts with 4 rollouts each (128$\times$4, mean 2,145.4 tokens).
  \item \textbf{284B \texttt{DeepSeek-V4.0-Flash} and 35B \texttt{Qwen3.5-35B-A3B}:} Both stratify without labels by sorting the 512-prompt pool on base mean output length into shortest and longest subsets (135 prompts $\times 4$ rollouts per pool on 35B).
  \item \textbf{8B \texttt{Qwen3-8B}:} Because dense 8B lacks MoE expert isolation, a self-sampled long pool concentrates 76.1\% of protection-axis energy on \texttt{lm\_head} (Appendix~\ref{app:beh_params}); 8B therefore stratifies extraction by coarse \texttt{MATH} difficulty tiers (\texttt{L1--2}, 135$\times$4 vs.\ \texttt{L4--5}, 135$\times$4), still using zero ground-truth answers.
\end{itemize}

Extraction stratification, offline calibration grouping, and blind evaluation difficulty tiers are defined strictly independently:

\begin{table}[h]
  \centering
  \small
  \begin{tabularx}{\linewidth}{@{}l l X@{}}
    \toprule
    \textbf{Stage} & \textbf{Purpose} & \textbf{Definition} \\
    \midrule
    \textbf{Extraction pool} & Build compression \& optional protection pools & 35B/284B/550B sorted by base sampled mean length; 8B by coarse \texttt{MATH} tiers (\texttt{L1--2} vs.\ \texttt{L4--5}). \\
    \textbf{Calibration set} & Compute offline $\KLtok$ and $\KLEH$ & 550B uses independent 4-domain 96-prompt set (24 each: math, science, code, instruction) split by within-domain median length; other models reuse extraction pools. \\
    \textbf{Blind test tiers} & Measure free-generation selectivity $\Dratio$ & Official \texttt{MATH} tiers (\texttt{L1--2} vs.\ \texttt{L4--5}); \texttt{MMLU-52} split into factual (25 subjects) vs.\ analytical (27 subjects). \\
    \bottomrule
  \end{tabularx}
\end{table}

\subsection{Complete Algorithm and Selection Rules}
\label{app:alg_pseudo}

\begin{table}[h]
\centering
\small
\begin{tabularx}{\linewidth}{@{}X@{}}
\toprule
\textbf{Algorithm 1:} \StratEdit{} Offline Static Weight Editing \\
\midrule
\textbf{Input:} Base weights $\theta_0$; unlabeled extraction pool $D_{\mathrm{ext}}$; calibration set $D_{\mathrm{cal}}$; target token-level forward $\KL^\ast$; initial radius $s_0 \approx 0.06$; $M_{\mathrm{cal}} = 5$; writing tolerances $\epsilon = 10^{-5}$, $\mathrm{tol} = 10^{-4}$, $T_{\max} = 15$ ($25$ for dense 3-axis). \\[3pt]
\textbf{1. Trajectory sampling, stratification \& row/column guards:} \\
\quad Sample $K_s$ rollouts per prompt in $D_{\mathrm{ext}}$ under native \thinktag{} template; split into compression pool $\mathcal{S}_E$ and optional protection pool $\mathcal{S}_H$ (Appendix~\ref{app:alg_pool}). \\
\quad \textbf{if} architecture contains high-curvature \texttt{mHC} (284B, 550B) \textbf{then} keep forward/hidden backward intact; zero \texttt{mHC} parameter score channels before forming the dual Gram matrix (\texttt{mHC-Mask}). \\
\quad \textbf{if} pool has high truncation ($>10\%$) or heavy-tail outliers (35B, 550B) \textbf{then} estimate centered score energy $\hat{e}$ via random probes, set $\tau = \mathrm{Quantile}_{0.85}(\hat{e})$, assign $w = \min(1, \tau/\hat{e})$ (\texttt{Q85-Clip}); \textbf{else} $w \leftarrow 1$. \\
\quad Under strict IEEE FP32/FP64 semantics, compute top-3 empirical Fisher axes $u_0, u_1, u_2$ of $F = G G^\top$ and length gradient $\gL = G z$. \\[3pt]
\textbf{2. Spectral gating, orientation \& optional long-chain protection:} \\
\quad Compute $\gamL(u) = |u^\top \gL|/\|\gL\|_2$ and max single-prompt share $m_q(u)$ for $u_0, u_1, u_2$ on $\mathcal{S}_E$. Retain at most 2 axes (descending $\gamL$) with $\gamL(u) \ge 0.20$ and $m_q(u) < 0.15$; orient as $d_{\mathrm{comp}} = -\mathrm{sign}(u^\top \gL)\,u$. \\
\quad \textbf{if} explicit long-chain protection enabled (8B, 284B) \textbf{then} select highest-$\gamL$ axis from $\mathcal{S}_H$, orient $d_{\mathrm{prot}} = +\mathrm{sign}(u^\top \gL^{(\mathcal{S}_H)})\,u$, and place first in basis. \\
\quad Orthogonalize in FP64 via two-pass modified Gram--Schmidt: $B = [b_1,\dots,b_K] \leftarrow \mathrm{MGS2}([d_1,\dots,d_K])$; compute normalized weights $\mathbf{w}$ via Eq.~\eqref{eq:weights}. \\[3pt]
\textbf{3. Offline AutoKL calibration \& split-precision writing:} \\
\quad Partition parameters into $\mathcal{M}_{\mathrm{bf16}}$, $\mathcal{M}_{\mathrm{fp32}}$, and $\mathcal{M}_{\mathrm{frozen}}$. Zero $B$ on $\mathcal{M}_{\mathrm{frozen}}$ and re-orthonormalize on $\mathcal{M}_{\mathrm{bf16}} \cup \mathcal{M}_{\mathrm{fp32}}$ so $\Gamma_{\mathrm{bf16}} + \Gamma_{\mathrm{fp32}} = I$. \\
\quad \textbf{for} $t = 0, 1, \dots, M_{\mathrm{cal}}$ \textbf{do} \\
\qquad $\theta' \leftarrow \mathrm{SplitPrecisionQiter}(\theta_0, B, s_t \mathbf{w};\, \mathcal{M}_{\mathrm{bf16}}, \mathcal{M}_{\mathrm{fp32}}, \mathcal{M}_{\mathrm{frozen}})$ \hfill (Appendix~\ref{app:num_split}) \\
\qquad $\KL_t \leftarrow \KLtok(\pi_{\theta_0} \| \pi_{\theta'};\, D_{\mathrm{cal}})$ \\
\qquad \textbf{if} $|\KL_t - \KL^\ast| / \KL^\ast \le 0.05$ \textbf{then break} \textbf{else} $s_{t+1} \leftarrow s_t \sqrt{\KL^\ast / \KL_t}$ \\[3pt]
\textbf{Output:} Static weights $\theta'$ (or dense delta $\Delta\theta = \theta' - \theta_0$), served with the original decoder. \\
\bottomrule
\end{tabularx}
\end{table}

\textbf{Gate thresholds and protection-axis rule.} The compression dual gate ($\gamL \ge 0.20$ and $m_q < 0.15$) applies uniformly across all models. Because long-pool trajectories naturally carry higher variance and prompt concentration, explicit protection directly takes the highest-$\gamL$ axis of $\mathcal{S}_H$ without the $m_q < 0.15$ constraint. In the 8B label-free control (Table~\ref{tab:ablation_8b_35b}), we retain the same three-axis index structure as the coarse-tier baseline.

\subsection{Direction Combination and Calibration Objective}
\label{app:alg_comb}

Let $B = [b_1,\dots,b_K] = \mathrm{MGS2}([d_1,\dots,d_K])$ with source pools $\mathcal{S}_j$. With explicit protection ($d_1$ as protection axis), normalized weights $\mathbf{w} \in \mathbb{R}^K$ and target coordinates $\mathbf{c}(s)$ are
\begin{equation}
  \tilde{w}_1 = \bprot\,\gamL^{(\mathcal{S}_1)}(d_1), \qquad
  \tilde{w}_j = \gamL^{(\mathcal{S}_j)}(d_j)\;(j \ge 2), \qquad
  \mathbf{w} = \frac{\tilde{\mathbf{w}}}{\|\tilde{\mathbf{w}}\|_2}, \qquad
  \mathbf{c}(s) = s\,\mathbf{w}.
  \label{eq:weights}
\end{equation}
Without protection, all compression axes use $\tilde{w}_j = \gamL^{(\mathcal{S}_j)}(d_j)$. With protection enabled, 8B sets $\bprot = 1$ while 284B sets $\bprot = 0.45$ because \texttt{mHC-Mask} amplifies protection leverage (Appendix~\ref{app:ds_284b}). Calibration uses full-vocabulary FP32 token-level forward KL:
\begin{equation}
  \KLtok(\pi_{\theta_0} \| \pi_{\theta'}) = \frac{1}{N_{\mathrm{cal}}} \sum_{i=1}^{N_{\mathrm{cal}}} \frac{1}{L_i} \sum_{t=1}^{L_i} \sum_{v \in \mathcal{V}} \pi_{\theta_0}(v \mid x_i, y_{i,<t}) \log \frac{\pi_{\theta_0}(v \mid x_i, y_{i,<t})}{\pi_{\theta'}(v \mid x_i, y_{i,<t})}.
  \label{eq:kltok}
\end{equation}

\subsection{Per-Model Main Configurations}
\label{app:alg_models}

Table~\ref{tab:model_configs} summarizes the unique main-result configuration for each of the four primary models. Cross-checkpoint transfer directly adds the 0910 delta to \texttt{DeepSeek-V4.1-Flash-1214} without re-extraction or recalibration.

\begin{table}[h]
  \centering
  \caption{\textbf{Summary of main \StratEdit{} configurations across four primary models.}}
  \label{tab:model_configs}
  \scriptsize
  \setlength{\tabcolsep}{3.5pt}
  \resizebox{\linewidth}{!}{%
  \begin{tabular}{@{}l l l c l c c@{}}
    \toprule
    \textbf{Model} & \textbf{Arch.\ / Backbone} & \textbf{Extraction \& Axes} & \textbf{Prot.} & \textbf{Frozen Set} & \textbf{Tgt / Real KL} & \textbf{Mod.\ Wt.} \\
    \midrule
    \texttt{Qwen3-8B} & 36L Dense, 8.19B & Coarse (\texttt{L1--2}), 2-axis (\texttt{u0, u2}) & Yes (\texttt{L4--5 u1}, $\bprot=1$) & None & 0.250 / 0.246 (HO 0.288) & \textbf{0.281\%} \\
    \texttt{Qwen3.5-35B-A3B} & 40L GDN+MoE, 34.66B & Self-strat.\ + prompt \texttt{Q85}, 2-axis (\texttt{u1, u2}) & No & None (half-ULP keeps 99.81\% experts) & 0.050 / 0.049 & \textbf{0.241\%} \\
    \texttt{DS-V4.0-Flash} & 43L mHC+MoE, 284.4B & Self-strat.\ + \texttt{mHC-Mask} & Yes ($\bprot=0.45$) & All 256 routed experts & 0.075 / 0.072 & \textbf{0.038\%} \\
    \texttt{DS-V4.1-Flash-0910} & 40L mHC+CSA2+MoE, 551.84B & Self-strat.\ \texttt{Short} + traj.\ \texttt{Q85} + \texttt{mHC-Mask}, 1-axis (\texttt{u0}) & No & All 384 routed experts, \texttt{Engram}, emb.\ \& head & 0.050 / 0.0522 & \textbf{0.030\%} \\
    \bottomrule
  \end{tabular}%
  }
\end{table}

%% file: sections/B_eval.tex
\section{Evaluation Protocol and Statistical Inference}
\label{app:eval}

\subsection{Data Splits and Token-Counting Conventions}
\label{app:eval_split}

Deduplicated by normalized prompt text, all blind test prompts have zero overlap with the 512-prompt extraction pool, calibration sets, 512-prompt dev controls, and the 6,400-prompt online RL training split. For 8B, 35B, and 284B, \texttt{AutoKL} reuses extraction \thinktag{} trajectories; 550B calibrates offline on an independent four-domain 96-prompt set (24 prompts each from math, science, code, and instruction following, 8K cap).

The 0.6B--284B blind suite comprises fixed 512-prompt stratified splits of \texttt{MATH-512} \citep{hendrycks2021math}, \texttt{GSM8K-512} \citep{cobbe2021gsm8k}, \texttt{K\&K-512} \citep{xie2025kk}, and \texttt{MMLU-52} \citep{hendrycks2021mmlu} (52 non-math subjects: 252 factual easy and 260 analytical hard prompts), plus sliding-window \texttt{WikiText-2} perplexity \citep{merity2017wikitext} (\texttt{max\_len=2048, stride=512}). \texttt{MATH-512} samples 4 rollouts per prompt (2,048 responses). In Table~\ref{tab:main}, 35B \texttt{MATH-512} uses its official setting ($T=0.6$, $\mathrm{top\_p}=0.95$, $\mathrm{top\_k}=20$; OOD at $T=1.0$), while 8B and 284B use $T=1.0$; OOD hard/easy length ratio treats multi-step \texttt{K\&K} as hard and \texttt{GSM8K}/\texttt{MMLU-52} as easy. Output length in Table~\ref{tab:main} includes both \thinktag{} and final answer (excluding prompt); Figure~\ref{fig:where_saved}a analyzes the \thinktag{} segment alone at $T=1.0$.

\subsection{Three Evaluation Suites on 550B}
\label{app:eval_550b}

Table~\ref{tab:eval_550b} summarizes the three independent 550B evaluation suites, all run with $T=0.6$, $\mathrm{top\_p}=0.95$, and paired same-seed sampling.

\begin{table}[h]
  \centering
  \caption{\textbf{Overview of the three independent 550B evaluation suites.}}
  \label{tab:eval_550b}
  \small
  \begin{tabularx}{\linewidth}{@{}l X X l@{}}
    \toprule
    \textbf{Suite} & \textbf{Samples \& Budgets} & \textbf{Arms Compared} & \textbf{Main Text} \\
    \midrule
    \textbf{All-9 Benchmarks} & 1,333 prompts, 1,523 pairs; task caps 8K--24K (32K ctx) & Base, StratEdit, config ablations, \texttt{Concise Prompt} / \texttt{NoWAIT} & Tables~\ref{tab:main},~\ref{tab:all9}; Fig.~\ref{fig:550b_all9}a--b \\
    \textbf{Long-Reasoning 8} & 728 prompts, 1,638 pairs; 4K--32K replay, 48K gen., 80K cont. & Base, StratEdit, direction/step ablations & Fig.~\ref{fig:550b_long}a; Table~\ref{tab:long80k} \\
    \textbf{1214 Transfer} & 440 math + 1,012 OOD = 1,452 pairs & 1214 base vs.\ 1214 + 0910 12.9\,GB delta & Table~\ref{tab:transfer}; Fig.~\ref{fig:550b_long}b \\
    \bottomrule
  \end{tabularx}
\end{table}

\textbf{All-9 generation limits and difficulty grouping.} Table~\ref{tab:main}'s 550B ratio $D$ groups tasks into an easier set (1,023 pairs: \texttt{HumanEval+} \citep{chen2021evaluating,liu2023evalplus} and \texttt{IFEval} \citep{zhou2023ifeval} at 8K; \texttt{GPQA-Diamond} \citep{rein2024gpqa} at 16K; \texttt{AIME24} at 24K) and a harder set (500 pairs: \texttt{SuperGPQA-Hard} \citep{du2025supergpqa} at 16K; \texttt{HMMT Feb 2025}, \texttt{Omni-MATH Hard} \citep{gao2024omnimath}, \texttt{BRUMO 2025}, and \texttt{CMIMC 2025} at 24K), weighted equally per rollout. Mean output drops from 3,254 to 2,265 tokens on the easier group ($-30.39\%$) and from 10,234 to 8,684 tokens on the harder group ($-15.15\%$).

\textbf{Long-Reasoning 8 grouping.} The easier group comprises \texttt{AIME25} and \texttt{GPQA-Diamond} (438 pairs); the harder group adds \texttt{Beyond-AIME} to the five regular hard tasks (1,200 pairs). At 48K, easier mean length drops $8{,}894 \to 6{,}641$ ($-25.3\%$) vs.\ harder $12{,}936 \to 10{,}334$ ($-20.1\%$), $\Dratio = 1.07\;[0.98, 1.18]$; at 80K, easier drops $9{,}317 \to 7{,}172$ ($-23.0\%$) vs.\ harder $14{,}197 \to 11{,}275$ ($-20.6\%$), $\Dratio = 1.03\;[0.92, 1.17]$ (10,000 task-stratified prompt-cluster bootstrap resamples).

\textbf{Operational definitions of generation, replay, and continuation.}
\begin{itemize}
  \item \textbf{Actual generation (48K):} Maximum generation 49,152 tokens (52,224 context) across \texttt{SuperGPQA-Hard} (200$\times$1), \texttt{GPQA-Diamond} (198$\times$1), \texttt{Omni-MATH Hard} (100$\times$1), \texttt{Beyond-AIME} (100$\times$1), and four 8-sample Olympiads (\texttt{AIME25} 240, \texttt{HMMT Feb 2025} 240, \texttt{BRUMO 2025} 240, \texttt{CMIMC 2025} 320), plus \texttt{MMLU-52} (512) and \texttt{HotpotQA-500} \citep{yang2018hotpotqa} (500).
  \item \textbf{Hard-budget replay (4K--32K):} Checks whether existing 48K traces finished naturally and answered correctly within $B \in \{4\mathrm{K}, 8\mathrm{K}, 12\mathrm{K}, 16\mathrm{K}, 24\mathrm{K}, 32\mathrm{K}\}$, without regeneration.
  \item \textbf{Exact prefix continuation (80K):} All \textbf{274} traces truncated at 48K across the four 80K arms (77, 64, 66, 67 traces) are continued losslessly from their exact token prefixes to 81,920 tokens (86,016 context); finished traces keep their 48K results, keeping the denominator at 1,638 pairs.
\end{itemize}

\subsection{Scoring Rules and Statistical Inference}
\label{app:eval_stats}

\textbf{Scoring.} Math and Olympiad tasks extract the last \boxedtok{} strictly after \closethink{} and verify symbolic equivalence via SymPy; truncated outputs score 0. Science MCQs (\texttt{GPQA-Diamond}, \texttt{SuperGPQA-Hard}, \texttt{MMLU-52}) use official answer keys; \texttt{HumanEval+} runs unit tests; \texttt{IFEval} uses the official constraint verifier; \texttt{HotpotQA-500} reports exact match (EM). All arms share identical extractors and verifiers.

\textbf{Inference.} Paired accuracy differences $\Delta\mathrm{Acc}$ and $\log(\Dratio)$ compute 95\% CIs via prompt-cluster paired bootstrap \citep{efron1993bootstrap} (10,000--20,000 resamples); $p$-values use two-sided exact prompt-level sign-flip or permutation tests with Holm--Bonferroni correction \citep{holm1979simple} (6 budget levels on 550B, 20 hypotheses on open models, 9 patches on 284B). Paired accuracy decomposes into four mutually exclusive terms:
\begin{equation}
  \Delta\mathrm{Acc} = \Delta_{\mathrm{Pure\_NT}} + \Delta_{\mathrm{Untrunc\_Rescue}} + \Delta_{\mathrm{New\_Trunc}} + \Delta_{\mathrm{Both\_Trunc}}.
  \label{eq:acc_decomp}
\end{equation}

\textbf{Right-truncation latent-length imputation sensitivity.} Imputing every 16,384-token truncated \texttt{MATH 16K} sample to 24,576 and 32,768 tokens preserves positive difficulty selectivity ($\log(\Dratio) > 0$) across all models: \texttt{284B} full-prot (0.54\% base trunc.): $\Dratio = 1.253 \to 1.315 \to 1.372$; \texttt{35B} $T=0.6$ (9.42\%) / $T=1.0$ (12.65\%): $\log(\Dratio) = +0.4403 \to +0.5492 \to +0.6398$ / $+0.2619 \to +0.2159 \to +0.1848$; \texttt{8B} main (2.10\%): $\log(\Dratio) = +0.1635 \to +0.1275 \to +0.0936$ ($\Dratio: 1.18 \to 1.10$); \texttt{R1-Llama-8B} (0.59\%, adversarial assignment): $\log(\Dratio) = +0.1728 \to +0.1255 \to +0.0794$.

%% file: sections/C_gradient_vs_fisher.tex
\section{First-Order Length Gradient vs.\ Empirical Fisher Spectral Filtering}
\label{app:grad_fisher}

\subsection{Spectral Projection and Direct Gradient}
\label{app:grad_proj}

Let $G \in \mathbb{R}^{P \times N}$ be the weighted centered score factor and $z \in \mathbb{R}^N$ the weighted centered log-length vector. Under the singular value decomposition $G = \sum_j \sqrt{\lambda_j}\,u_j v_j^\top$, both $F = G G^\top = \sum_j \lambda_j u_j u_j^\top$ and $\gL$ share the spectral expansion
\begin{equation}
  \gL = G z = \sum_j \sqrt{\lambda_j} \langle v_j, z \rangle\, u_j.
  \label{eq:spectral_gl}
\end{equation}
On a single compression pool (before protection, freezing, or quantization), the $\gamL$-weighted sum of selected axes satisfies
$\sum_{j \in J} -\mathrm{sign}(u_j^\top \gL)\,\gamL(u_j)\,u_j = -\frac{1}{\|\gL\|_2} P_J \gL$, whose normalization gives Eq.~\eqref{eq:spec_proj}. Since $P_J^\top P_J = P_J$,
\begin{equation}
  \cos^2(d_{\mathrm{spec}}, d_{\mathrm{direct}}) = \frac{\|P_J \gL\|_2^2}{\|\gL\|_2^2} = \sum_{j \in J} \gamL(u_j)^2.
  \label{eq:cos_spec}
\end{equation}
\textbf{Role of second-order information and connection to one-step REINFORCE.} Over all unit vectors, $\gL^\top d$ is minimized by $d_{\mathrm{direct}}$; restricted to $\mathrm{span}\{u_j\}_{j \in J}$, it is minimized by $d_{\mathrm{spec}}$. Under fixed-pool on-policy sampling with uniform weights and reward $r = -\log L$, within-prompt centered $-\gL$ equals the leave-one-out REINFORCE policy gradient up to the constant $(K_s - 1)/K_s$. Our 550B direct-gradient ablations keep identical stratification, \texttt{Q85-Clip}, \texttt{mHC-Mask}, freezing, \texttt{AutoKL}, and split-precision writing, replacing only spectral projection with $-\gL$ (zero online RL).

\subsection{35B Same-Pool Dev Comparison}
\label{app:grad_35b}

On the 35B self-sampled short pool, $u_1$ and $u_2$ cover $0.226^2 + 0.247^2 \approx 11.2\%$ of length-gradient energy. Sharing identical trajectories, prompt-level \texttt{Q85-Clip}, and iterative writing (target coordinates 0.025 for $-\gL$ vs.\ $(0.020, 0.020)$ for Fisher 2-axis), Table~\ref{tab:q35_dev} shows that Fisher spectral filtering beats direct $-\gL$ on accuracy, length, truncation, and sparsity simultaneously.

\begin{table}[h]
  \centering
  \caption{\textbf{35B same-pool dev comparison} (\texttt{MATH 16K}).}
  \label{tab:q35_dev}
  \small
  \begin{tabular}{@{}lcccc@{}}
    \toprule
    \textbf{35B Dev Method} & \textbf{Accuracy} & \textbf{Mean Tokens} & \textbf{Truncation} & \textbf{Mod.\ Wt.} \\
    \midrule
    Base & 79.74\% & 7,818 & 15.09\% & 0\% \\
    Direct length gradient ($-\gL$) & 85.74\% & 5,476 & 9.18\% & 0.140\% \\
    \textbf{Fisher 2-axis (\texttt{u1 + u2})} & \textbf{87.50\%} & \textbf{5,178} & \textbf{6.64\%} & \textbf{0.121\%} \\
    \bottomrule
  \end{tabular}
\end{table}

\subsection{Separating Spectral Filtering and Protection on 550B}
\label{app:grad_kl}

For small step radius $s$, token-level forward KL approximates $\KLtok(s) \approx \frac{1}{2} s^2 u^\top F^{\mathrm{tok}} u$, so $\KLEH \approx (u^\top F_E^{\mathrm{tok}} u)/(u^\top F_H^{\mathrm{tok}} u)$ is independent of $s$. Table~\ref{tab:550b_kl} isolates source pool, spectral filtering, and protection on the 550B four-domain 96-prompt calibration set (all calibrated to $\KL \approx 0.05$). In the noisy \texttt{Mid-Refl} pool, direct $-\gL$ inverts selectivity (0.639), whereas Fisher $u_0$ restores $>1$ selectivity (1.070) and protection boosts it to 1.715. In the pure \texttt{Short} pool, $u_0$ already aligns tightly with $-\gL$ ($\cos = 0.9049$ in the dense core, 81.9\% energy), giving $\KLEH > 6$ for both.

\begin{table}[h]
  \centering
  \caption{\textbf{550B dense-core energy coverage and offline $\KLEH$ selectivity} (overall $\KL \approx 0.05$).}
  \label{tab:550b_kl}
  \small
  \begin{tabular}{@{}lcccc@{}}
    \toprule
    \textbf{Source Pool} & \textbf{Dense-Core $\gL$ Coverage} & \textbf{Direct $-\gL$} & \textbf{Fisher $u_0$} & \textbf{$u_0$ + Prot.} \\
    \midrule
    Reflection (\texttt{Mid-Refl}) & 39.6\% ($\cos=0.6293$) & 0.639 (inv.) & 1.070 & 1.715 \\
    Short (\texttt{Short}) & \textbf{81.9\%} ($\cos=0.9049$) & 6.249 & \textbf{6.412} & N/A \\
    \bottomrule
  \end{tabular}
\end{table}

\subsection{Free-Generation Behavior and Full Spectral Statistics}
\label{app:grad_gen}

On 550B \texttt{Mid-Refl} without protection, direct $-\gL$ rescues more truncated All-9 problems (Table~\ref{tab:all9_ablation}) at the cost of $-1.22$\,pp at 48K (Table~\ref{tab:long_replay}). On the clean \texttt{Short} pool, Fisher $u_0$ and direct $-\gL$ perform closely at 48K and 80K, with $u_0$ retaining a slight edge in accuracy, compression, and fewer remaining truncations at lower parameter modification (Table~\ref{tab:550b_short_vs_grad}). Table~\ref{tab:spec_stats} compiles top-3 $\gamL$ statistics across all five model scales.

\begin{table}[h]
  \centering
  \caption{\textbf{550B \texttt{Short}-pool Fisher $u_0$ vs.\ direct $-\gL$ on 8 long-reasoning tasks} (1,638 pairs).}
  \label{tab:550b_short_vs_grad}
  \small
  \begin{tabular}{@{}lccccc@{}}
    \toprule
    \textbf{Method} & \textbf{48K Acc.} & \textbf{48K Len} & \textbf{80K Acc.} & \textbf{80K Red.} & \textbf{80K Trunc.} \\
    \midrule
    \textbf{StratEdit (Fisher $u_0$)} & \textbf{88.71\%} & 9,346 & \textbf{89.93\%} & \textbf{21.05\%} & \textbf{29} \\
    Direct gradient ($-\gL$) & 88.52\% & 9,344 & 89.68\% & 20.24\% & 36 \\
    \bottomrule
  \end{tabular}
\end{table}

\begin{table}[h]
  \centering
  \caption{\textbf{Empirical Fisher spectral statistics ($\gamL$) across representative source pools (0.6B--550B).}}
  \label{tab:spec_stats}
  \scriptsize
  \setlength{\tabcolsep}{4pt}
  \begin{tabularx}{\linewidth}{@{}l l c X@{}}
    \toprule
    \textbf{Model} & \textbf{Pool} & $\gamL(u_0 / u_1 / u_2)$ & \textbf{Notes \& Empirical Outcome} \\
    \midrule
    \texttt{Qwen3-8B} & Easy \texttt{L1--2} (\thinktag{}) & \textbf{0.558} / 0.257 / \textbf{0.501} & Selects \texttt{u0, u2}; low KL, strong selectivity \\
    \texttt{Qwen3-8B} & Hard \texttt{L4--5} (\thinktag{}) & 0.244 / \textbf{0.370} / 0.094 & \texttt{u1} used as explicit protection axis \\
    \texttt{Qwen3-8B} & Unstratified mixed & \textbf{0.505} / 0.188 / 0.095 & Hard queries take 80.5\% energy; deep KL rises to 0.572 \\
    \texttt{Qwen3-8B} & Standard CoT template & 0.257 / 0.392 / 0.036 & Cosine with \thinktag{} axes only 0.01--0.04 \\
    \texttt{Qwen3-0.6B} & Self-sampled easy & \textbf{0.474} / 0.084 / 0.016 & Under-saturated base; compression hurts accuracy \\
    \texttt{R1-Llama-8B} & Single-mode zero-prompt & \textbf{0.270} / 0.058 / 0.063 & Cross-family transfer works ($\Dratio = 1.19$) \\
    \texttt{R1-Llama-8B} & Decoupled control & \textbf{0.021} / 0.059 / 0.135 & Below 0.20 gate; accuracy drops 8.2\,pp \\
    \texttt{Qwen3.5-35B} & Self-sampled easy + \texttt{Q85} & 0.079 / \textbf{0.226} / \textbf{0.247} & Auto-skips \texttt{u0}; selects \texttt{u1, u2} \\
    \texttt{Qwen3.5-35B} & Unstratified mixed & 0.019 / 0.057 / 0.048 & 1 looping prompt hijacks 91.1\%; uniform degradation \\
    \texttt{DS-V4.1-Flash} & \texttt{Short} (\texttt{mHC-Mask+Q85}) & \textbf{0.900} / 0.167 / 0.026 & $m_q=[0.023, 0.027, 0.028]$; 550B main method \\
    \texttt{DS-V4.1-Flash} & \texttt{Mid-Refl} (\texttt{mHC-Mask+Q85}) & \textbf{0.622} / 0.392 / 0.195 & $m_q=[0.052, 0.279, 0.395]$; source ablation \\
    \texttt{DS-V4.1-Flash} & \texttt{Mid-Refl} (with \texttt{mHC}) & 0.286 / 0.115 / 0.459 & \texttt{mHC} hijacks 93.8\% energy; $m_q=0.215$ \\
    \texttt{DS-V4.1-Flash} & \texttt{Long} protection pool & \textbf{0.611} / 0.045 / 0.066 & $m_q=0.445$; contains deep \texttt{L39} channel \\
    \bottomrule
  \end{tabularx}
\end{table}

%% file: sections/D_opensource_baselines.tex
\section{Open-Source Models, External Baselines, and Operating Boundaries}
\label{app:baselines}

\subsection{Blind Benchmarks, Temperature Controls, and Boundaries (0.6B, 8B, 35B, R1-Llama-8B)}
\label{app:base_open}

Table~\ref{tab:open_panel} summarizes \texttt{Qwen3-8B} and \texttt{Qwen3.5-35B-A3B} ($T=1.0$), Table~\ref{tab:q35_temps} compares both 35B sampling regimes using the exact same weight delta, and Table~\ref{tab:boundary_transfer} evaluates the under-saturated lower bound (\texttt{Qwen3-0.6B}) and cross-family transfer (\texttt{R1-Llama-8B} \citep{deepseek2025r1,grattafiori2024llama3}).

\begin{table}[h]
  \centering
  \caption{\textbf{Multi-benchmark blind evaluation on \texttt{Qwen3-8B} and \texttt{Qwen3.5-35B-A3B}} ($T=1.0$). $^\dagger$ Passes unified 20-hypothesis Holm correction ($p_{\mathrm{Holm}} < 0.05$, Table~\ref{tab:holm_open}). At $T=0.6$, edited 8B reaches 92.0\% / 1,950 tokens ($\Dratio=1.17^\dagger$).}
  \label{tab:open_panel}
  \scriptsize
  \setlength{\tabcolsep}{3.5pt}
  \resizebox{\linewidth}{!}{%
  \begin{tabular}{@{}lcccccc@{}}
    \toprule
    \textbf{Model \& Method} & \textbf{Mod.\ Wt.} & \textbf{\texttt{MATH 16K} Acc / $\Delta$Len / $\Dratio$} & \textbf{\texttt{K\&K}} & \textbf{\texttt{MMLU-52} ($\Dratio$)} & \textbf{\texttt{GSM8K}} & \textbf{\texttt{WikiText-2} PPL} \\
    \midrule
    \texttt{Qwen3-8B} Base & 0\% & 92.6\% / 4,485 / ref & 95.9\% & 82.9\% / ref & 93.8\% & 8.59 \\
    \textbf{\texttt{Qwen3-8B} StratEdit} & \textbf{0.281\%} & \textbf{92.3\%} / \textbf{$-57\%$} / \textbf{1.18}$^\dagger$ & \textbf{98.5\%} & 82.2\% (0.96) & \textbf{94.3\%} & 9.98 ($+16.1\%$) \\
    \texttt{Qwen3.5-35B-A3B} Base & 0\% & 83.3\% / 7,745 / ref & 98.5\% & 75.0\% / ref & 85.4\% & 6.06 \\
    \textbf{\texttt{Qwen3.5-35B-A3B} StratEdit} & \textbf{0.241\%} & \textbf{93.3\%} / \textbf{$-57\%$} / \textbf{1.30}$^\dagger$ & \textbf{99.8\%} & \textbf{89.2\%} (\textbf{1.10}$^\ast$) & \textbf{91.2\%} & \textbf{6.06 ($+0.05\%$)} \\
    \bottomrule
  \end{tabular}%
  }
\end{table}

\begin{table}[h]
  \centering
  \caption{\textbf{35B \texttt{MATH-512} (16K) under two sampling regimes} using the exact same weight delta (Base $\to$ StratEdit; $\Delta$Acc computed before rounding).}
  \label{tab:q35_temps}
  \small
  \resizebox{\linewidth}{!}{%
  \begin{tabular}{@{}lcccc@{}}
    \toprule
    \textbf{Sampling Setting} & \textbf{Mean Tokens} & \textbf{Truncation} & \textbf{Accuracy} & \textbf{$\Delta$Acc (pp)} \\
    \midrule
    $T=0.6$, $\mathrm{top\_p}=0.95$, $\mathrm{top\_k}=20$ & 6,758 $\to$ 2,939 & 9.42\% $\to$ 2.15\% & 89.79\% $\to$ 93.07\% & $+3.27$ \\
    $T=1.0$, $\mathrm{top\_p}=1$, no top-k & 7,745 $\to$ 3,337 & 12.65\% $\to$ 1.76\% & 83.25\% $\to$ 93.31\% & $+10.06$ \\
    \bottomrule
  \end{tabular}%
  }
\end{table}

Under both temperatures, 35B converges to $\approx 93\%$ accuracy, with net gains coming overwhelmingly from rescued truncated prompts (69 of 67 net gains from 136 truncated prompts at $T=0.6$; 194 of 206 from 121 prompts at $T=1.0$). Per-tier on \texttt{MATH 16K} ($T=1.0$): 8B cuts \texttt{L1} by 64\% (2,139 $\to$ 768, 98.1\% acc.) vs.\ \texttt{L5} by 51\% (6,581 $\to$ 3,211, trunc.\ 6.5\% $\to$ 1.5\%, 90.2\% $\to$ 89.6\%), widening \texttt{L5/L1} from $3.1\times$ to $4.2\times$; 35B cuts \texttt{L1} by 66\% (3,620 $\to$ 1,237, 98.1\%) while reducing \texttt{L5} truncation from 25.8\% to 5.8\% (10,837 $\to$ 5,327), lifting \texttt{L5} accuracy from 72.7\% to 91.2\% (\texttt{L5/L1}: $3.0\times \to 4.3\times$).

\textbf{Under-saturated lower bound and cross-family transfer.} On under-saturated \texttt{Qwen3-0.6B} (\texttt{MATH L1--2} 83.6\%, \texttt{GSM8K} 75.0\%), long chains still carry necessary derivation, so unsupervised compression degrades accuracy---delineating the ``trim redundancy when saturated, unlock reasoning when under-saturated'' boundary with \citet{lin2026steepest}. On single-mode \texttt{R1-Llama-8B}, modifying just \textbf{0.093\%} of weights along the gated axis ($\gamL = 0.270$) shortens outputs and lifts accuracy across all four 8K blind benchmarks (16K \texttt{MATH}: $-25.7\%$, $\Dratio=1.19^\dagger$; 16K \texttt{K\&K}: $-11.3\%$), whereas a decoupled control axis ($\gamL = 0.021$) drops accuracy everywhere.

\begin{table}[h]
  \centering
  \caption{\textbf{Under-saturated lower bound (\texttt{Qwen3-0.6B}) and cross-family transfer (\texttt{R1-Llama-8B})} on four 8K blind benchmarks (512 prompts $\times 4$ rollouts).}
  \label{tab:boundary_transfer}
  \scriptsize
  \setlength{\tabcolsep}{3.5pt}
  \begin{tabular}{@{}lccccc@{}}
    \toprule
    \textbf{Model \& Config} & \textbf{Mod.\ Wt.} & \textbf{\texttt{MATH} Acc / $\Delta$Len} & \textbf{\texttt{GSM8K} Acc / $\Delta$Len} & \textbf{\texttt{K\&K} Acc / $\Delta$Len} & \textbf{\texttt{MMLU-52} Acc} \\
    \midrule
    \texttt{Qwen3-0.6B} Base & 0\% & 67.29\% / 3,749 & 74.95\% / 1,675 & 60.35\% / 4,345 & 51.95\% \\
    \quad Unsup.\ 1-axis (mild 0.010) & 0.21\% & 59.81\% / $-31.2\%$ & 65.53\% / $-50.1\%$ & 48.24\% / $-37.0\%$ & 49.07\% \\
    \quad Unsup.\ 2-axis + prot. & 0.29\% & 63.67\% / $-2.3\%$ & 69.48\% / $+0.7\%$ & 57.96\% / $+10.2\%$ & 49.27\% \\
    \quad Unsup.\ 1-axis (strong 0.025) & 0.45\% & 36.23\% / $-72.9\%$ & 49.02\% / $-78.7\%$ & 19.82\% / $-78.5\%$ & 40.04\% \\
    \midrule
    \texttt{R1-Llama-8B} Base & 0\% & 86.04\% / 3,243 & 88.28\% / 1,893 & 69.29\% / 5,765 & 69.53\% \\
    \quad \textbf{Gated axis ($\gamL=0.270$)} & \textbf{0.093\%} & \textbf{86.23\% / $-23.7\%$} & \textbf{88.96\% / $-28.4\%$} & \textbf{75.15\% / $-8.3\%$} & \textbf{70.41\%} \\
    \quad Decoupled ($\gamL=0.021$) & 0.22\% & 77.83\% / $+8.0\%$ & 74.27\% / $-29.8\%$ & 61.08\% / $-13.1\%$ & 63.57\% \\
    \bottomrule
  \end{tabular}
\end{table}

\subsection{Inference-Time Baselines and Output-Layer Thresholding}
\label{app:base_inf}

On \texttt{Qwen3-8B} with identical prompts, seeds, and verifiers, we compare five inference-time baselines (Table~\ref{tab:q8b_baselines}): concise prompts (\texttt{TTP-Adaptive}/\texttt{TTP-Concise}, which cut \texttt{MMLU-52} 26.8\%/47.5\% at 82.3\%/82.2\% but drop \texttt{CoT 4K} by 2.3--2.7\,pp), \texttt{s1} budget forcing (\texttt{cap=1280, wrap=2048}, matched to StratEdit's 1,918 tokens), \texttt{DEER} ($\lambda \in \{0.95, 0.99, 0.995\}$; even $\lambda=0.995$ exits early on 84.6\% of \texttt{MATH} and 91.6\% of \texttt{K\&K}), \texttt{NoWAIT} (stalls at $-13.6\%$ on \texttt{MATH}), and \texttt{SEAL} (best layer \texttt{L23}, 12-point dev sweep; collapses to 61.5\% at $\lambda=3.0$). Table~\ref{tab:stop_thresh} compares output-layer \closethink{} thresholding (\texttt{StopBias}, \texttt{StopWeight}) against mid-layer StratEdit across 8B and 550B, exposing the early-exit overflow cliff.

\begin{table}[h]
  \centering
  \caption{\textbf{\texttt{Qwen3-8B} inference-time baseline comparison} (512 prompts $\times 4$ rollouts).}
  \label{tab:q8b_baselines}
  \scriptsize
  \setlength{\tabcolsep}{3.8pt}
  \begin{tabular}{@{}lcccccc@{}}
    \toprule
    \textbf{Method} & \textbf{Overhead} & \textbf{\texttt{MATH 16K} Acc / $\Delta$Len} & $\Dratio$ & \textbf{\texttt{K\&K 8K}} & \textbf{\texttt{MMLU-52 8K}} & \textbf{\texttt{GSM8K 8K}} \\
    \midrule
    8B Base & None & 92.63\% / 4,485 & ref & 95.85\% & 82.86\% & 93.75\% \\
    \texttt{s1} (\texttt{cap=1280}) & Hard cap & 87.84\% / $-57.2\%$ & fixed cap & 84.13\% & 79.83\% & 88.48\% \\
    \texttt{DEER} ($\lambda=0.995$) & 3.19 probes & 78.66\% / $-65.4\%$ & 1.05 & 72.85\% & 80.96\% & 88.92\% \\
    \texttt{NoWAIT} & Vocab mask & 92.10\% / $-13.6\%$ & 1.03 & 95.95\% & 82.67\% & 94.00\% \\
    \texttt{SEAL} (para., \texttt{L23}) & Act.\ hook & 92.19\% / $-24.9\%$ & 0.98 & 96.73\% & \textbf{83.45\%} & 90.23\% \\
    \texttt{SEAL-cont} (\texttt{L23}) & Act.\ hook & 91.89\% / $-33.9\%$ & 1.07 & 97.80\% & 82.08\% & 93.12\% \\
    \textbf{8B StratEdit} & \textbf{None} & \textbf{92.33\% / $-57.2\%$} & \textbf{1.18}$^\dagger$ & \textbf{98.49\%} & 82.23\% & \textbf{94.29\%} \\
    \bottomrule
  \end{tabular}
\end{table}

\begin{table}[h]
  \centering
  \caption{\textbf{Output-layer \closethink{} thresholding vs.\ backbone \StratEdit{}} across 8B and 550B. On 8B, \texttt{StopBias\_16} and \texttt{StopWeight\_0.30} invert selectivity ($\Dratio = 0.95, 0.78$ vs.\ $1.18^\dagger$). On 550B Hard-6 ($N=618$), base is 71.20\% / 8,719 (16.99\% trunc.), \texttt{StopBias (+16)} crashes to 38.67\% / $+56.3\%$ (54.37\% trunc.), while \StratEdit{} reaches 73.95\% / $-18.0\%$ (13.92\% trunc.).}
  \label{tab:stop_thresh}
  \scriptsize
  \setlength{\tabcolsep}{3.5pt}
  \begin{tabular}{@{}llcccc@{}}
    \toprule
    \textbf{Model / Suite} & \textbf{Method} & \textbf{Acc.\ ($\Delta$Acc)} & \textbf{Total Len ($\Delta$Len)} & \textbf{Think / Answer (tok)} & \textbf{Trunc.} \\
    \midrule
    \multirow{4}{*}{\shortstack[l]{\textbf{8B} \texttt{MATH 16K}\\($N=2{,}048$)}}
      & Base & 92.63\% & 4,485 & 3,866 / 619 & 2.10\% \\
      & \texttt{StopBias\_16} (\closethink{} $+16$) & 91.85\% ($-0.78$\,pp) & \textbf{4,934 ($+10.0\%$)} & 3,457 / \textbf{1,476 (2.4$\times$)} & 2.93\% \\
      & \texttt{StopWeight\_0.30} (\texttt{lm\_head}) & \textbf{89.21\% ($-3.42$\,pp)} & \textbf{5,194 ($+15.8\%$)} & 3,304 / \textbf{1,889 (3.1$\times$)} & 1.42\% \\
      & \textbf{StratEdit (backbone)} & \textbf{92.33\% ($-0.30$\,pp)} & \textbf{1,918 ($-57.2\%$)} & \textbf{1,446 / 471} & \textbf{0.39\%} \\
    \midrule
    \multirow{4}{*}{\shortstack[l]{\textbf{550B} All-9\\($N=1{,}523$)}}
      & Base & 76.95\% & 5,546 & 5,274 / 271 & 12.67\% \\
      & \texttt{StopBias (+12)} & 78.00\% ($+1.05$\,pp) & 5,291 ($-4.6\%$) & 5,002 / 288 & 12.48\% \\
      & \texttt{StopBias (+16)} & \textbf{59.55\% ($-17.40$\,pp)} & \textbf{7,483 ($+34.9\%$)} & \textbf{1,133 / 6,349 (23.4$\times$)} & \textbf{31.71\%} \\
      & \textbf{StratEdit (spine short axis)} & \textbf{79.12\% ($+2.17$\,pp)} & \textbf{4,373 ($-21.2\%$)} & \textbf{4,140 / 232} & \textbf{8.86\%} \\
    \bottomrule
  \end{tabular}
\end{table}

\subsection{Training-Time Baselines (Online RL)}
\label{app:base_rl}

On \texttt{Qwen3-8B}, we run 100 on-policy RL steps on 6,400 zero-overlap \texttt{MATH} prompts (batch $32 \times 8$, AdamW $\mathrm{lr}=10^{-6}$, $\beta_{\KL}=0$, max response 8,192): \texttt{Think-RLVR} uses binary accuracy rewards $R_i \in \{-1, +1\}$ (111.6 NPU$\cdot$h), while \texttt{LenPen-GRPO} ($\alpha=0.4$, 72.1 NPU$\cdot$h) applies within-group standardized length penalty $R_i = 1 - \alpha\sigma(z_{L,i})$ to correct rollouts \citep{arora2025training}.

\textbf{Algebraic cause of variance-normalization collapse.} On a saturated base, $\approx 80\%$ of groups (25--27 of 32) are all-correct. Inside all-correct groups, GRPO standard-deviation normalization cancels $\alpha$ (up to $\epsilon$):
\begin{equation}
  A_i = \frac{R_i - \bar{R}}{\mathrm{std}(R) + \epsilon} \approx -\frac{\sigma(z_{L,i}) - \overline{\sigma(z_L)}}{\mathrm{std}(\sigma(z_L))}.
  \label{eq:grpo_collapse}
\end{equation}
Because $z_{L,i}$ is scale-invariant in absolute length, without a length floor or KL anchor $\approx 80\%$ of groups keep pushing equal-magnitude negative gradients regardless of how short outputs already are, triggering irreversible collapse once mean length falls below $\approx 1{,}000$ tokens (Table~\ref{tab:rl_log}). Meanwhile, \texttt{Think-RLVR-100} consumes 111.6 NPU$\cdot$h (vs.\ 3.9\,min on 8 NPUs for 8B Fisher extraction, Table~\ref{tab:cost}), cutting length by only 25\% with no selectivity ($\Dratio = 0.98$).

\begin{table}[h]
  \centering
  \caption{\textbf{\texttt{Qwen3-8B} 100-step online RL logs and blind \texttt{MATH 16K} checkpoints.} \texttt{Think-RLVR-100} blind results: \texttt{MATH 16K} 93.07\% / 3,362 ($-25\%$, $\Dratio=0.98$), \texttt{K\&K} 97.71\%, \texttt{GSM8K} 94.34\%.}
  \label{tab:rl_log}
  \scriptsize
  \setlength{\tabcolsep}{4pt}
  \resizebox{\linewidth}{!}{%
  \begin{tabular}{@{}lccc@{}}
    \toprule
    \textbf{Steps / Ckpt} & \textbf{\texttt{Think-RLVR} Train (Acc / Len / $\|\nabla\|$)} & \textbf{\texttt{LenPen-GRPO} Train (Acc / Len / $\|\nabla\|$)} & \textbf{Blind \texttt{MATH 16K} (\texttt{LenPen-GRPO})} \\
    \midrule
    \texttt{Step 01--20} & 84.16\% / 4,077 / 0.063 & 85.33\% / 3,825 / 0.139 & Train log only \\
    \texttt{Step 41--60 (s60)} & 84.79\% / 3,797 / 0.062 & 90.21\% / 2,097 / 0.213 & \texttt{s60}: 92.72\% / 1,568 (\texttt{CoT 4K} 82.7\%) \\
    \texttt{Step 71--80 (s80)} & 85.82\% / 3,543 / 0.071 & 88.79\% / 1,197 / 0.323 & \texttt{s80}: 91.21\% / 827 (\texttt{CoT 4K} 77.3\%) \\
    \texttt{Step 81--90} & 85.20\% / 3,617 / 0.066 & 75.08\% / 514 / 0.785 & Train log only \\
    \texttt{Step 91--100 (s100)} & 90.04\% / 3,359 / 0.066 & 45.27\% / 76 / 3.546 & \texttt{s100}: 51.66\% / 125 (\texttt{L5} 28.5\%) \\
    \bottomrule
  \end{tabular}%
  }
\end{table}

\subsection{Component Ablations and Unified Holm Correction}
\label{app:base_ablation}

Tables~\ref{tab:ablation_8b_35b} and~\ref{tab:holm_open} report component ablations and unified multiple-testing results on 8B, 35B, and \texttt{R1-Llama-8B}. On 8B, removing $\Qiter$ (single-step BF16 rounding) allows rounding to swallow effective step size (KL drops from 0.288 to 0.175), weakening compression and selectivity; removing protection or reversing Gram--Schmidt order degrades \texttt{CoT 4K}; unstratified extraction pushes held-out KL to 0.572. On high-truncation 35B, forcing explicit protection pushes hard problems back toward truncation. Across 20 unified Holm-corrected $\Dratio$ tests, 17/20 pass, including all 6 zero-dev \texttt{AutoKL} configs ($p_{\mathrm{Holm}} \le 0.0301$).

\begin{table}[h]
  \centering
  \caption{\textbf{8B and 35B component and writing ablations} ($T=1.0$, blind \texttt{MATH 16K} and \texttt{CoT 4K}).}
  \label{tab:ablation_8b_35b}
  \scriptsize
  \setlength{\tabcolsep}{4pt}
  \begin{tabular}{@{}lcccc@{}}
    \toprule
    \textbf{Ablation Config} & \textbf{Mod.\ Wt.} & \textbf{\texttt{MATH 16K} Acc / Len / $\Dratio$} & \textbf{\texttt{CoT 4K} Acc ($\Delta$)} & \textbf{Held-Out KL} \\
    \midrule
    \textbf{8B StratEdit (\texttt{AutoKL} main)} & 0.281\% & \textbf{92.33\%} / \textbf{1,918} / \textbf{1.18}$^\dagger$ & 83.54\% ($-1.07$) & 0.288 \\
    8B Dev control & 0.226\% & 91.80\% / 1,978 / 1.17$^\dagger$ & 83.59\% ($-1.03$) & 0.253 \\
    \quad w/o $\Qiter$ (single-step BF16) & 0.183\% & 92.63\% / 2,194 / 1.11 & 84.28\% ($-0.34$) & 0.175 \\
    \quad Reversed Gram--Schmidt & 0.240\% & 91.99\% / 1,785 / 1.19 & 82.86\% ($-1.76^\ast$) & 0.255 \\
    \quad No protection (2 easy axes) & 0.181\% & 92.43\% / 1,622 / 1.10 n.s. & 82.62\% ($-2.00^\ast$) & 0.225 \\
    \quad Label-free \texttt{AutoKL} & 0.201\% & 92.72\% / 2,174 / 1.18$^\dagger$ & 80.37\% ($-4.25^{***}$) & 0.289 \\
    \midrule
    \textbf{35B StratEdit (label-free \texttt{AutoKL})} & 0.241\% & \textbf{93.31\%} / \textbf{3,337} / \textbf{1.30}$^\dagger$ & \textbf{92.77\%} ($+1.46^{**}$) & \textbf{0.049} \\
    35B Light & 0.196\% & 92.38\% / 3,823 / 1.28$^\dagger$ & 92.68\% ($+1.37^{**}$) & 0.033 \\
    35B Forced long-chain protection & 0.247\% & 91.26\% / 3,723 / 1.33$^\dagger$ & 91.94\% ($+0.63$) & 0.062 \\
    \bottomrule
  \end{tabular}
\end{table}

\begin{table}[h]
  \centering
  \caption{\textbf{Excerpt of unified Holm correction on open-model blind \texttt{MATH 16K} $\Dratio$} ($m=20$, 17/20 pass).}
  \label{tab:holm_open}
  \scriptsize
  \resizebox{\linewidth}{!}{%
  \begin{tabular}{@{}lccccc@{}}
    \toprule
    \textbf{Representative Config (vs.\ 16K Base)} & $\Dratio$ & $\log(\Dratio)$ [95\% CI] & $p_{\mathrm{raw}}$ & $p_{\mathrm{Holm}}$ & \textbf{Result} \\
    \midrule
    35B StratEdit ($T=1.0$ / $T=0.6$) & \textbf{1.30 / 1.55} & $+0.2619$ / $+0.4403$ & 0.0001 & \textbf{0.0020} & \textbf{PASS} \\
    \texttt{R1-Llama-8B} single-mode ($T=1.0$) & \textbf{1.19} & $+0.1728$ [$+0.092, +0.250$] & 0.0001 & \textbf{0.0020} & \textbf{PASS} \\
    8B StratEdit ($T=1.0$ / $T=0.6$) & \textbf{1.18 / 1.17} & $+0.1635$ / $+0.1589$ & 0.0017 / 0.0050 & \textbf{0.0187 / 0.0301} & \textbf{PASS} \\
    8B Label-free \texttt{AutoKL} ($T=1.0$ / $T=0.6$) & \textbf{1.18 / 1.17} & $+0.1671$ / $+0.1559$ & 0.0018 / 0.0043 & \textbf{0.0187 / 0.0301} & \textbf{PASS} \\
    8B No protection (2 easy axes, $T=1.0$) & 1.10 & $+0.0968$ [$+0.013, +0.180$] & 0.1029 & 0.2058 & n.s. \\
    \bottomrule
  \end{tabular}%
  }
\end{table}

%% file: sections/E_deepseek_ablations.tex
\section{DeepSeek Per-Task Results and Configuration Ablations}
\label{app:deepseek}

\subsection{284B \texttt{DeepSeek-V4.0-Flash}}
\label{app:ds_284b}

Table~\ref{tab:ds284_main} summarizes nine routed-expert-frozen configurations on 284B, and Table~\ref{tab:ds284_ood} reports cross-domain and non-thinking \texttt{CoT 4K} checks. At matched calibration KL, setting $\bprot \in \{0, 0.45, 0.70, 1.00\}$ lowers the mean pre-stop $\Delta\log p_{\mathrm{stop}}$ on 48 fixed hard prefixes monotonically from $+1.007$ to $+0.167$, $-0.014$, and $-0.103$, preserving higher hard-problem retention during free generation.

\begin{table}[h]
  \centering
  \caption{\textbf{284B \texttt{DeepSeek-V4.0-Flash} nine configurations and protection sweep.}}
  \label{tab:ds284_main}
  \scriptsize
  \setlength{\tabcolsep}{3pt}
  \resizebox{\linewidth}{!}{%
  \begin{tabular}{@{}lcccc@{}}
    \toprule
    \textbf{Config (Strat.\ / \texttt{mHC} / $\bprot$ / Mod.\ Wt.)} & \textbf{\texttt{MATH 16K} Acc / $\Delta$Len (\texttt{E / H})} & $\Dratio$ ($p$ / 9-arm $p_{\mathrm{Holm}}$) & \textbf{\texttt{MMLU-52} Acc / $\Delta$Len ($\Dratio$)} & \textbf{Blind $\KLEH$} \\
    \midrule
    \textbf{284B Base} (0\%, trunc.\ 0.54\%) & 93.56\% / 1,180 (485 / 1,717) & 1.000 & 91.80\% / 653 & ref \\
    \textbf{StratEdit Main} (0-lbl, \texttt{mHC-Mask}, 0.45, 0.038\%) & \textbf{93.85\%} / \textbf{$-21.9\%$} ($-31.8\%$ / $-17.9\%$) & \textbf{1.204} (.0048 / \textbf{.0240}) & \textbf{91.89\%} / \textbf{$-36.2\%$} (\textbf{1.163}) & 1.082 \\
    Full-Prot (0-lbl, \texttt{mHC-Mask}, 1.00, 0.045\%) & 93.56\% / $-5.0\%$ ($-20.1\%$ / $+0.1\%$) & \textbf{1.253} (.0001 / \textbf{.0009}) & 91.46\% / $-18.8\%$ (1.083) & 1.066 \\
    Coarse-tier ctrl (\texttt{L1--2}, \texttt{mHC-Mask}, 0.48, 0.040\%) & \textbf{93.95\%} / $-6.9\%$ ($-19.4\%$ / $-2.4\%$) & \textbf{1.212} (.0003 / \textbf{.0018}) & 91.26\% / $-20.9\%$ (1.042) & 1.294 \\
    High-Prot (0-lbl, \texttt{mHC-Mask}, 0.70, 0.042\%) & 93.70\% / $-16.6\%$ ($-25.4\%$ / $-12.6\%$) & \textbf{1.172} (.0135 / \textbf{.0405}) & 91.02\% / $-28.0\%$ (1.131) & 1.096 \\
    Unmasked \texttt{mHC} ctrl (\texttt{L1--2}, $\KL\approx 0.048$) & 93.90\% / $-20.8\%$ ($-23.8\%$ / $-18.6\%$) & 1.068 (.186 n.s.) & 91.41\% / $-25.9\%$ (1.070) & 1.107 \\
    Over-prot.\ ctrl 1 (0-lbl, same-KL \texttt{mHC-Mask}) & 92.72\% / $+37.4\%$ & 1.317 (.0001 / .0009) & 90.23\% / $+26.2\%$ (1.149) & 1.239 \\
    Over-prot.\ ctrl 2 (\texttt{L1--2}, full) & 92.58\% / $+44.1\%$ & 1.380 (.0001 / .0009) & 90.33\% / $+29.5\%$ (1.174) & 1.274 \\
    Unprotected (same KL, $\bprot=0.00$, 0.025\%) & 94.14\% / $-39.8\%$ ($-36.9\%$ / $-39.2\%$) & 0.963 (.553 n.s.) & 91.41\% / $-49.0\%$ (0.912) & 0.998 \\
    Unprotected deep ($\bprot=0.00$, 0.035\%) & 93.75\% / $-48.8\%$ ($-38.6\%$ / $-50.3\%$) & 0.810 (.0056 inv.) & 91.55\% / $-58.0\%$ (0.795) & 0.909 \\
    \bottomrule
  \end{tabular}%
  }
\end{table}

\begin{table}[h]
  \centering
  \caption{\textbf{284B OOD and non-thinking \texttt{CoT 4K} verification} (512 prompts $\times 4$ rollouts). $^\ast$ Independent re-run of main StratEdit confirms 94.58\% (339 tok) on \texttt{GSM8K 8K} and 99.85\% (1,664 tok, 0 trunc., \texttt{Pass@4=100\%}) on \texttt{K\&K 16K}.}
  \label{tab:ds284_ood}
  \small
  \resizebox{\linewidth}{!}{%
  \begin{tabular}{@{}lccc@{}}
    \toprule
    \textbf{Representative Config} & \textbf{Non-Thinking \texttt{CoT 4K}} & \textbf{\texttt{GSM8K}} & \textbf{\texttt{K\&K 16K}} \\
    \midrule
    \textbf{284B Base} & 93.56\% & 94.19\% (452 tok) & 99.46\% (1,835 tok) \\
    \textbf{StratEdit Main} ($\bprot=0.45$) & \textbf{93.70\%} (380 tok) & \textbf{94.24\%} (347 tok, $-23.1\%$)$^\ast$ & \textbf{99.90\%} (1,649 tok, $-10.2\%$)$^\ast$ \\
    Full-Prot ($\bprot=1.00$) & \textbf{94.24\%} & 94.38\% & \textbf{99.95\%} \\
    High-Prot ($\bprot=0.70$) & 93.95\% & 94.34\% & 99.90\% \\
    Unprotected deep ($\bprot=0.00$) & 92.19\% & \textbf{94.92\%} & 98.54\% \\
    \bottomrule
  \end{tabular}%
  }
\end{table}

\subsection{550B All-9 Cross-Domain Benchmarks and Source-Pool Ablations}
\label{app:ds_all9}

Table~\ref{tab:all9_ablation} compares source pools, explicit protection, and direct gradient on All-9 (1,523 pairs). Under 8K--24K task caps, \texttt{Mid-Refl} compresses further and rescues more truncated responses (adding protection eliminates the $-1.38$\,pp degradation of unprotected \texttt{Mid-Refl} on the both-untruncated subset), whereas under wide 48K budgets the \texttt{Short} single axis best preserves accuracy (Table~\ref{tab:long_design}). Table~\ref{tab:all9_tasks} lists per-task breakdowns.

\begin{table}[h]
  \centering
  \caption{\textbf{550B All-9 ablations} (1,523 pairs; base accuracy 76.95\%).}
  \label{tab:all9_ablation}
  \small
  \begin{tabular}{@{}lccccc@{}}
    \toprule
    \textbf{Configuration} & \textbf{Source Pool} & \textbf{Prot.} & \textbf{Mod.\ Wt.} & \textbf{Accuracy} & \textbf{$\Delta$Len} \\
    \midrule
    \textbf{StratEdit (Main)} & \texttt{Short} & No & \textbf{0.030\%} & \textbf{79.12\%} & \textbf{$-21.2\%$} \\
    Source ablation (Fisher $u_0$) & \texttt{Mid-Refl} & No & 0.033\% & 79.71\% & $-35.2\%$ \\
    Source + protection ablation & \texttt{Mid-Refl} & Yes & 0.041\% & 80.30\% & $-30.9\%$ \\
    Direct-gradient ablation ($-\gL$) & \texttt{Mid-Refl} & No & 0.040\% & 81.29\% & $-34.3\%$ \\
    \bottomrule
  \end{tabular}
\end{table}

\begin{table}[h]
  \centering
  \caption{\textbf{550B All-9 per-task breakdown} (cells report \texttt{Acc / $\Delta$Len}).}
  \label{tab:all9_tasks}
  \scriptsize
  \setlength{\tabcolsep}{2.8pt}
  \begin{tabular}{@{}lcccccc@{}}
    \toprule
    \textbf{Benchmark ($N$, Cap)} & \textbf{Base (Len)} & \textbf{Concise} & \textbf{\texttt{NoWAIT}} & \textbf{StratEdit} & \textbf{Refl+Prot} & \textbf{Refl $-\gL$} \\
    \midrule
    \texttt{HumanEval+} (164, 8K) & 90.85\% (886) & 90.24 / $-28.3$ & 90.24 / $-17.4$ & 90.24 / \textbf{$-46.0$} & 89.02 / $-41.2$ & 90.85 / $-51.7$ \\
    \texttt{IFEval} (541, 8K) & 90.02\% (2,320) & 90.20 / $-1.1$ & 87.98 / $-10.8$ & 90.02 / \textbf{$-33.0$} & 91.13 / $-42.3$ & 91.31 / $-40.8$ \\
    \texttt{GPQA-Diamond} (198, 16K) & 76.26\% (6,082) & 80.30 / $-7.9$ & 83.33 / $-21.5$ & 80.30 / $-29.6$ & 82.32 / $-36.0$ & 86.87 / $-43.8$ \\
    \texttt{AIME24} (120, 24K) & 92.50\% (6,036) & 95.00 / $-14.3$ & 95.00 / $-12.9$ & \textbf{95.83} / $-24.1$ & 94.17 / $-36.5$ & 94.17 / $-45.5$ \\
    \texttt{HMMT Feb 2025} (60, 24K) & 78.33\% (9,712) & 75.00 / $-0.8$ & 78.33 / $-13.9$ & 75.00 / $-10.2$ & \textbf{80.00} / $-28.2$ & 71.67 / $-31.3$ \\
    \texttt{Omni-MATH Hard} (100, 24K) & 36.00\% (15,789) & 37.00 / $-3.7$ & 38.00 / $-5.9$ & 37.00 / \textbf{$-8.9$} & 41.00 / $-15.9$ & 45.00 / $-19.6$ \\
    \texttt{BRUMO 2025} (60, 24K) & 70.00\% (6,212) & 78.33 / $-17.3$ & 76.67 / $-23.8$ & 73.33 / $-13.4$ & 75.00 / $-37.4$ & 75.00 / $-29.4$ \\
    \texttt{CMIMC 2025} (80, 24K) & 66.25\% (11,565) & 62.50 / $-2.2$ & 66.25 / $-8.7$ & \textbf{71.25} / $-20.5$ & 70.00 / $-29.5$ & 68.75 / $-34.1$ \\
    \texttt{SuperGPQA-Hard} (200, 16K) & 48.00\% (8,288) & 51.00 / $-9.5$ & 55.50 / $-14.3$ & 56.50 / $-20.2$ & 59.00 / $-30.0$ & 61.00 / $-32.5$ \\
    \midrule
    \textbf{All-9 Total (1,523)} & \textbf{76.95\%} (5,546) & 78.14 / $-6.6$ & 78.66 / $-13.0$ & \textbf{79.12 / $-21.2$} & 80.30 / $-30.9$ & 81.29 / $-34.3$ \\
    \bottomrule
  \end{tabular}
\end{table}

\subsection{Long-Reasoning Budget Curves (4K--80K)}
\label{app:ds_long}

Tables~\ref{tab:long_replay},~\ref{tab:long_design}, and~\ref{tab:long_tasks} present all six configurations across 4K--32K replay, 48K actual generation, and 80K exact continuation on the eight long-reasoning benchmarks (1,638 pairs), plus OOD checks on \texttt{MMLU-52} and \texttt{HotpotQA-500}. Switching to the aggressive \texttt{Mid-Refl} pool costs $-1.71$\,pp (with protection) or $-1.22$\,pp ($-\gL$) at 48K, directly motivating our main \texttt{Short} single-axis choice.

\begin{table}[h]
  \centering
  \caption{\textbf{Eight long-reasoning benchmarks: 4K--32K hard-budget replay and 48K actual generation} (1,638 pairs). $^\dagger$ Passes 6-level Holm correction ($p_{\mathrm{Holm}} < 0.05$).}
  \label{tab:long_replay}
  \scriptsize
  \setlength{\tabcolsep}{3pt}
  \resizebox{\linewidth}{!}{%
  \begin{tabular}{@{}lccccccc@{}}
    \toprule
    \textbf{Config (Mod.\ Wt.)} & \textbf{4K} & \textbf{8K} & \textbf{12K} & \textbf{16K} & \textbf{24K} & \textbf{32K} & \textbf{48K (Actual)} \\
    \midrule
    Base & 33.94\% & 52.81\% & 65.45\% & 72.28\% & 80.10\% & 84.62\% & \textbf{88.83\%} \\
    \textbf{StratEdit (Main, 0.030\%)} & 45.79 (+11.84$^\dagger$) & 62.64 (+9.83$^\dagger$) & 71.73 (+6.29$^\dagger$) & 76.62 (+4.33$^\dagger$) & 82.78 (+2.69$^\dagger$) & 85.84 (+1.22) & 88.71 ($-0.12$) \\
    Smaller step (KL=0.028, 0.026\%) & 42.67 (+8.73$^\dagger$) & 61.42 (+8.61$^\dagger$) & 70.09 (+4.64$^\dagger$) & 74.30 (+2.01$^\dagger$) & 80.34 (+0.24) & 84.74 (+0.12) & \textbf{88.83} (0.00) \\
    \texttt{Short} direct $-\gL$ (0.033\%) & 47.86 (+13.92$^\dagger$) & 64.53 (+11.72$^\dagger$) & 72.04 (+6.59$^\dagger$) & 76.92 (+4.64$^\dagger$) & 83.09 (+2.99$^\dagger$) & 85.90 (+1.28) & 88.52 ($-0.31$) \\
    \texttt{Mid-Refl} + Prot (0.041\%) & 50.92 (+16.97$^\dagger$) & 65.38 (+12.58$^\dagger$) & 73.14 (+7.69$^\dagger$) & 77.66 (+5.37$^\dagger$) & 82.42 (+2.32) & 84.43 ($-0.18$) & 87.12 ($-1.71$) \\
    \texttt{Mid-Refl} $-\gL$ (0.040\%) & 53.48 (+19.54$^\dagger$) & 69.11 (+16.30$^\dagger$) & 76.43 (+10.99$^\dagger$) & 79.91 (+7.63$^\dagger$) & 83.94 (+3.85$^\dagger$) & 85.71 (+1.10) & 87.61 ($-1.22$) \\
    \bottomrule
  \end{tabular}%
  }
\end{table}

\begin{table}[h]
  \centering
  \caption{\textbf{550B wide-budget design choices: step size and source pool} ($\Delta$Acc vs.\ same-budget base).}
  \label{tab:long_design}
  \small
  \begin{tabular}{@{}lcccc@{}}
    \toprule
    \textbf{Design Variant} & \textbf{Target KL} & \textbf{Mod.\ Wt.} & \textbf{48K Red.\ / $\Delta$Acc} & \textbf{80K Red.\ / $\Delta$Acc} \\
    \midrule
    \textbf{StratEdit (\texttt{Short} 1-axis)} & 0.050 & 0.030\% & \textbf{21.16\%} / $-0.12$\,pp & \textbf{21.05\%} / $-0.61$\,pp \\
    Same axis, smaller step & 0.028 & 0.026\% & 12.27\% / $0.00$\,pp & 12.65\% / $-0.24$\,pp \\
    \texttt{Mid-Refl} + long-chain prot. & 0.050 & 0.041\% & 32.7\% / $-1.71$\,pp & Not continued \\
    \bottomrule
  \end{tabular}
\end{table}

\begin{table}[h]
  \centering
  \caption{\textbf{550B 48K $\to$ 80K per-task breakdown (remaining 80K truncations in parentheses) and OOD checks.} Exact periodic loops in 80K truncated tails are comparable across base (11.4\%, 4/35) and edited arms (13.8\%--14.8\%, 4--5 traces).}
  \label{tab:long_tasks}
  \scriptsize
  \setlength{\tabcolsep}{3.5pt}
  \resizebox{\linewidth}{!}{%
  \begin{tabular}{@{}lcccc@{}}
    \toprule
    \textbf{Task (Pairs)} & \textbf{Base 48K $\to$ 80K (tr.)} & \textbf{StratEdit 48K $\to$ 80K (tr.)} & \textbf{Small Step 48K $\to$ 80K (tr.)} & \textbf{\texttt{Short} $-\gL$ 48K $\to$ 80K (tr.)} \\
    \midrule
    \texttt{AIME25} (240) & 98.75\% $\to$ 100.0\% (0) & 96.67\% $\to$ 97.1\% (1) & 97.92\% $\to$ 98.3\% (1) & 97.50\% $\to$ 98.3\% (1) \\
    \texttt{HMMT Feb 2025} (240) & 95.42\% $\to$ 97.1\% (4) & 96.67\% $\to$ 97.9\% (2) & 97.92\% $\to$ \textbf{99.6\%} (1) & 95.42\% $\to$ 96.7\% (3) \\
    \texttt{BRUMO 2025} (240) & 98.33\% $\to$ 98.3\% (0) & 97.50\% $\to$ 97.5\% (2) & 97.08\% $\to$ 97.5\% (0) & 98.33\% $\to$ 98.3\% (0) \\
    \texttt{CMIMC 2025} (320) & 97.50\% $\to$ 97.8\% (1) & 95.94\% $\to$ 96.6\% (2) & 96.56\% $\to$ 97.5\% (2) & 95.31\% $\to$ 96.2\% (3) \\
    \texttt{GPQA-Diamond} (198) & 87.88\% $\to$ 88.9\% (4) & 86.87\% $\to$ 87.4\% (5) & 88.38\% $\to$ 88.4\% (5) & 87.37\% $\to$ 88.9\% (7) \\
    \texttt{SuperGPQA-Hard} (200) & 61.50\% $\to$ 61.5\% (14) & 63.50\% $\to$ \textbf{64.0\%} (7) & 60.50\% $\to$ 61.0\% (10) & 62.00\% $\to$ 62.0\% (10) \\
    \texttt{Omni-MATH Hard} (100) & 69.00\% $\to$ 76.0\% (7) & 73.00\% $\to$ \textbf{79.0\%} (5) & 66.00\% $\to$ 76.0\% (7) & 72.00\% $\to$ 75.0\% (7) \\
    \texttt{Beyond-AIME} (100) & 75.00\% $\to$ 86.0\% (5) & 76.00\% $\to$ 82.0\% (5) & 81.00\% $\to$ 85.0\% (1) & 77.00\% $\to$ 82.0\% (5) \\
    \midrule
    \textbf{8-Task Total (1,638)} & \textbf{88.83\% $\to$ 90.54\%} (35) & \textbf{88.71\% $\to$ 89.93\%} (29) & \textbf{88.83\% $\to$ 90.29\%} (27) & 88.52\% $\to$ 89.68\% (36) \\
    OOD \texttt{MMLU-52} (512) & 92.19\% (797 tok) & \textbf{92.97\%} ($-34.1\%$) & 92.58\% ($-25.0\%$) & 92.77\% ($-36.7\%$) \\
    OOD \texttt{HotpotQA-500} (500) & 67.40\% (309 tok) & 68.40\% ($-43.3\%$) & 68.40\% ($-21.7\%$) & \textbf{69.20\%} ($-42.9\%$) \\
    \bottomrule
  \end{tabular}%
  }
\end{table}

\subsection{Zero-Shot Cross-Checkpoint Transfer: 0910 $\to$ 1214}
\label{app:ds_transfer}

Adding the 12.9\,GB 0910 delta (571 dense tensors, $\|\Delta\theta\|_2 = 0.0966$, 164.7M nonzero weights) directly onto \texttt{DeepSeek-V4.1-Flash-1214} preserves a realized delta cosine of 0.9179 and 85.3\% projection retention. In hard-budget replay on the 440 competition-math pairs, 4K/8K/12K/16K delivery leads the 1214 base by $+8.86 / +6.59 / +4.77 / +3.86$\,pp, while total wall-clock runtime across all 1,452 pairs drops from 59.1 to 42.3 minutes ($-28.4\%$), with only 1 periodic-loop truncation in each arm.

\begin{table}[h]
  \centering
  \caption{\textbf{\texttt{DeepSeek-V4.1-Flash-1214} zero-shot transfer breakdown} (1,452 pairs; overall $p=0.163$).}
  \label{tab:transfer_detail}
  \scriptsize
  \setlength{\tabcolsep}{3.5pt}
  \begin{tabular}{@{}lccccc@{}}
    \toprule
    \textbf{Subset / Task} & \textbf{Pairs} & \textbf{1214 Base (Len)} & \textbf{1214 + 0910 Delta (Len)} & \textbf{$\Delta$Acc [95\% CI] (pp)} & \textbf{$\Delta$Len} \\
    \midrule
    \texttt{AIME 2025} & 240 & 97.08\% (4,792) & 96.25\% (3,869) & $-0.83\;[-3.33,\;+1.67]$ & $-19.25\%$ \\
    \texttt{CMIMC 2025} & 200 & 89.00\% (7,285) & \textbf{89.50\%} (5,463) & $+0.50\;[-2.50,\;+3.50]$ & $-25.02\%$ \\
    \textbf{Math Total} & \textbf{440} & \textbf{93.41\%} (5,925) & \textbf{93.18\%} (4,594) & $\mathbf{-0.23\;[-2.09,\;+1.78]}$ & \textbf{$-22.47\%$} \\
    \texttt{MMLU-512} & 512 & 92.38\% (579) & \textbf{92.77\%} (346) & $+0.39\;[-0.78,\;+1.56]$ & $-40.19\%$ \\
    \texttt{HotpotQA-500} & 500 & 57.00\% (151) & \textbf{59.20\%} (104) & $+2.20\;[0.00,\;+4.40]$ & $-31.04\%$ \\
    \textbf{OOD Total} & \textbf{1,012} & \textbf{74.90\%} (367) & \textbf{76.19\%} (226) & $\mathbf{+1.28\;[+0.10,\;+2.57]}$ & \textbf{$-38.33\%$} \\
    \midrule
    \textbf{Pooled All} & \textbf{1,452} & \textbf{80.51\%} (2,051) & \textbf{81.34\%} (1,550) & $\mathbf{+0.83\;[-0.20,\;+1.90]}$ & \textbf{$-24.45\%$} \\
    \bottomrule
  \end{tabular}
\end{table}

%% file: sections/F_behavior_params.tex
\section{Behavioral Evidence and Parameter Anatomy}
\label{app:behavior}

\subsection{First Correct Answer and Post-Answer Verification}
\label{app:beh_tail}

\begin{itemize}
  \item \textbf{Matching and segmentation:} Within \thinktag{} $\dots$ \closethink{}, we locate the first occurrence of the normalized ground-truth answer (with numeric-boundary guards for integers to avoid substring false positives) to split thinking tokens into pre- and post-first-correct-answer segments across traces that reach the correct answer inside \thinktag{}.
  \item \textbf{Reflection markers and post-answer failure:} Case-insensitive whole-word counts track \texttt{wait}, \texttt{but}, \texttt{however}, \texttt{alternatively}, \texttt{let me check}, \texttt{verify}, \texttt{double-check}, \texttt{mistake}, and \texttt{recheck}. Hard post-answer failure rate measures the fraction of hard traces that reach the right answer inside \thinktag{} yet end up wrong (via truncation or self-overturning); under strict whole-word and numeric-context matching on 35B ($T=1.0$), this drops from 19.6\% to 4.1\% ($4.8\times$).
\end{itemize}

\textbf{Qualitative verification examples.} On \texttt{Qwen3-8B}, a single-axis edit cuts a 12-hour clock-chime summation from 5,637 down to 725 tokens while still checking the formula result (78) by explicit addition. On a geometry problem requiring the area of a region for a third triangle vertex in the first quadrant, the edited model constructs the diameter circle, verifies tangency to both boundary lines, and completes the proof in 4,560 tokens---solving a problem on which the base truncated at 8K.

\subsection{Stop-Site Local Response (550B Small-Step Ablation)}
\label{app:beh_stop}

To ensure accurate first-order local probing, we measure $\Delta\log p_{\mathrm{stop}}$ and trajectory KL on 128 zero-truncation fixed prefixes (96 easy/hard four-domain calibration traces plus 32 $>8$K Olympiad traces up to 20,332 tokens) using the small-step \texttt{Short} axis ($\KL^\ast = 0.028$, Table~\ref{tab:stop_probe}).

\begin{table}[h]
  \centering
  \caption{\textbf{550B fixed-prefix local response at natural \closethink{} stop sites} ($\KL^\ast=0.028$). Easy-over-Olympiad ratio is \textbf{4.12$\times$} for $\Delta\log p_{\mathrm{stop}}$ and \textbf{10.14$\times$} for group mean KL.}
  \label{tab:stop_probe}
  \small
  \begin{tabularx}{\linewidth}{@{}l c c X@{}}
    \toprule
    \textbf{Trajectory Group} & $n$ & \textbf{Mean $\Delta\log p_{\mathrm{stop}}$} & \textbf{Stop-Probability Shift \& Policy KL} \\
    \midrule
    \textbf{Easy} & 48 & $\mathbf{+0.206}$ & 95.8\% increase; $p_{\mathrm{stop}}: 0.768 \to 0.900$ (final 10\% reaches $+0.844$); mean KL $0.04735$ \\
    \textbf{Hard} & 48 & $+0.125$ & 75.0\% increase; $p_{\mathrm{stop}}: 0.814 \to 0.887$ (intermediate response) \\
    \textbf{Olympiad ($>8$K)} & 32 & $\mathbf{+0.050}$ & Median $+0.00002$ (virtually silent); mean KL $0.00467$ \\
    \bottomrule
  \end{tabularx}
\end{table}

\subsection{Parameter Distribution and Permutation Checks}
\label{app:beh_params}

\begin{itemize}
  \item \textbf{35B mirror split:} On \texttt{Qwen3.5-35B-A3B}, the 256 routed experts hold \textbf{92.94\%} of the 34.66B text backbone (32.21B) yet carry only 11.4\% of FP64 curvature and absorb just \textbf{2.98\%} of BF16 executed edit energy (99.81\% of routed weights untouched), while the shared spine (\texttt{gdn\_conv1d} 30.35\% \citep{yang2025gdn}, \texttt{attn\_proj} 20.11\%, \texttt{shared\_expert} 18.75\%, \texttt{gdn\_proj} 16.36\%) absorbs $>97\%$.
  \item \textbf{550B disjoint-pool circuit convergence and long-axis orthogonality:} Under \texttt{mHC-Mask+Q85}, the disjoint \texttt{Short} (159 tok) and \texttt{Mid-Refl} (1,216 tok, 0/128 prompt overlap) leading axes converge to the same modules and mid-layers---\texttt{attn\_o} 37.6\% / 39.4\%, \texttt{shared\_experts} 18.7\% / 18.5\%, layers \texttt{L13--L21} 56.8\% / 58.5\%. Meanwhile, a long-reasoning axis from 256 independent Olympiad prompts ($>10$K mean, $N_{\mathrm{eff}}=50.2$) has full-parameter cosine \textbf{0.0421} (99.82\% orthogonal) to \texttt{Short} $u_0$.
  \item \textbf{8B localization and disjoint permutation:} On dense \texttt{Qwen3-8B}, easy axis \texttt{u0} puts 54.3\% energy in \texttt{layers.6.mlp.down\_proj}, while a self-sampled hard protection axis puts 76.1\% in \texttt{lm\_head}. Across three random disjoint 135 vs.\ 135 splits, mean top-3 principal angle is $76.42^\circ$ (vs.\ $71.37^\circ$ for easy vs.\ hard), and in unstratified pools hard prompts supply 80.5\% of spectral energy (90/90 top-5 leverage traces are hard), confirming that unstratified failure stems from long-chain variance dominance.
\end{itemize}

\subsection{Layer Freezing and Spectral Whitening Ablations}
\label{app:beh_whiten}

On 440 competition-math pairs (\texttt{AIME25} 240 + \texttt{CMIMC 2025} 200, all calibrated to $\KL\approx 0.050$), Table~\ref{tab:whiten} shows that freezing deep layers \texttt{L30--L39} is statistically identical to full-spine editing ($p=1.000$), whereas \texttt{Polar-Muon} spectral whitening pushes offline $\KLEH$ to 8.36 (14.44 vs.\ $>8$K Olympiad) and BF16 cosine to 0.644 yet inflates executed weight norm \textbf{8$\times$} ($0.096 \to 0.770$), significantly hurting free-generation accuracy ($-3.18$\,pp, $p=0.0092$) and doubling truncations. Maintaining a compact executed norm ($\approx 0.07$--$0.10$) is thus essential for long-chain stability.

\begin{table}[h]
  \centering
  \caption{\textbf{550B deep-layer freezing and spectral whitening ablations} (440 pairs, $\KL\approx 0.050$). Offline $\KLEH$ is computed at realized split-precision BF16 step size (hence slightly different from initial calibration 6.412 in Table~\ref{tab:550b_kl}).}
  \label{tab:whiten}
  \scriptsize
  \begin{tabular}{@{}lcccc@{}}
    \toprule
    \textbf{Configuration} & \textbf{Offline $\KLEH$} & \textbf{\texttt{exec\_L2}} & \textbf{440-Pair Acc.\ ($\Delta$, $p_q$)} & \textbf{$\Delta$Len / Trunc.} \\
    \midrule
    \textbf{StratEdit (all 40L \texttt{Short} $u_0$)} & 6.36 & \textbf{0.096} & 423/440 (96.14\%, $-1.82$, .233) & $-25.6\%$ / 5 \\
    Freeze deep \texttt{L30--L39} & 6.49 & 0.101 & 424/440 (96.36\%, $-1.59$, .281) & $-25.6\%$ / 5 \\
    Polar-Muon whitening + freeze \texttt{L30--L39} & 8.36 & \textbf{0.770 (8$\times$)} & 417/440 (94.77\%, \textbf{$-3.18$}, \textbf{.0092}) & $-20.7\%$ / 10 \\
    \bottomrule
  \end{tabular}
\end{table}

%% file: sections/G_numerics_cost.tex
\section{Numerical Implementation and Computational Cost}
\label{app:numerics}

\subsection{Heavy-Tail Probing and Clipping (\texttt{Q85-Clip})}
\label{app:num_clip}

Before eigendecomposition, we estimate centered score energy cheaply and apply 85th-percentile Huber-like clipping:
\begin{itemize}
  \item \textbf{35B prompt-level clipping:} Using $b=4$ orthonormal random Gaussian probes $Q = [v_1,\dots,v_4]$ over the 40-layer shared dense subspace (2.45B params), we compute per-prompt energy $e_q = \sum_k \|Q^\top \tilde{s}_{q,k}\|_2^2$ during the first pass, set $\tau_{0.85} = \mathrm{Quantile}_{0.85}(\{e_q\})$, and assign $w_{q,k} = \min(1, \tau_{0.85}/e_q)$.
  \item \textbf{550B trajectory-level clipping:} Using $M=8$ unit-norm Rademacher probes to estimate per-trajectory centered dense energy $\hat{e}_{q,k}$, we set $\tau_{0.85} = \mathrm{Quantile}_{0.85}(\{\hat{e}_{q,k}\})$ and assign $w_{q,k} = \min(1, \tau_{0.85}/\hat{e}_{q,k})$.
\end{itemize}
Because weights remain fixed throughout solving and Eq.~\eqref{eq:fisher_gl} uses the weighted within-prompt centering operator $P_W$, the weighted empirical Fisher $F = \frac{1}{N} S^\top P_W^\top W P_W S$ stays strictly symmetric positive semidefinite.

\subsection{Pre-Gram Masking vs.\ Post-Hoc Zeroing}
\label{app:num_mask}

With fixed sample weights, parameter masking commutes with first-order linear aggregation ($\gL = G z$), but does \emph{not} commute with Fisher eigendecomposition.

\begin{proposition}[Influence of a high-curvature subspace on the leading eigenvector]
\label{prop:mhc}
Partition parameters orthogonally into a tiny high-curvature subspace $\mathcal{A}$ (e.g., \texttt{mHC}) and a core subspace $\mathcal{B}$, with row-partitioned score factor $G = [G_{\mathcal{A}}; G_{\mathcal{B}}]$ and dual Gram matrix $\mathcal{K} = \mathcal{K}_{\mathcal{A}} + \mathcal{K}_{\mathcal{B}}$, where $\mathcal{K}_{\mathcal{A}} = G_{\mathcal{A}}^\top G_{\mathcal{A}} \succeq 0$ and $\mathcal{K}_{\mathcal{B}} = G_{\mathcal{B}}^\top G_{\mathcal{B}} \succeq 0$. If the leading spectral gap of $\mathcal{K}_{\mathcal{A}}$ satisfies $\delta_{\mathcal{A}} = \lambda_0(\mathcal{K}_{\mathcal{A}}) - \lambda_1(\mathcal{K}_{\mathcal{A}}) > \|\mathcal{K}_{\mathcal{B}}\|_2$, then the global leading dual eigenvector $v_0$ and the leading eigenvector $v_0^{(\mathcal{A})}$ of $\mathcal{K}_{\mathcal{A}}$ satisfy the Davis--Kahan bound \citep{davis1970rotation}:
\begin{equation}
  \sin\angle\!\left(v_0,\, v_0^{(\mathcal{A})}\right) \le \frac{\|\mathcal{K}_{\mathcal{B}}\|_2}{\delta_{\mathcal{A}}} \le \frac{\|\mathcal{K}_{\mathcal{B}}\|_2}{\delta_{\mathcal{A}} - \|\mathcal{K}_{\mathcal{B}}\|_2}.
  \label{eq:davis_kahan}
\end{equation}
\end{proposition}

\begin{proof}
From $(\mathcal{K}_{\mathcal{A}} + \mathcal{K}_{\mathcal{B}}) v_0 = \lambda_0(\mathcal{K}) v_0$, we have $(\lambda_0(\mathcal{K}) I - \mathcal{K}_{\mathcal{A}}) v_0 = \mathcal{K}_{\mathcal{B}} v_0$. Letting $P_\perp = I - v_0^{(\mathcal{A})}(v_0^{(\mathcal{A})})^\top$, since $\mathcal{K}_{\mathcal{A}}$ has eigenvalues at most $\lambda_1(\mathcal{K}_{\mathcal{A}})$ on $\mathrm{ran}(P_\perp)$ and $\mathcal{K}_{\mathcal{B}} \succeq 0$ implies $\lambda_0(\mathcal{K}) \ge \lambda_0(\mathcal{K}_{\mathcal{A}})$, taking norms yields $\delta_{\mathcal{A}} \sin\angle(v_0, v_0^{(\mathcal{A})}) \le (\lambda_0(\mathcal{K}) - \lambda_1(\mathcal{K}_{\mathcal{A}}))\|P_\perp v_0\|_2 \le \|\mathcal{K}_{\mathcal{B}}\|_2$. Substituting $v_0 = \cos\theta\, v_0^{(\mathcal{A})} + \sin\theta\, w_\perp$ into $u_0 = G v_0 / \sqrt{\lambda_0(\mathcal{K})}$ and zeroing $\mathcal{A}$ post hoc leaves $u_{\mathcal{B}}^{\mathrm{post}} \propto \cos\theta\, G_{\mathcal{B}} v_0^{(\mathcal{A})} + \sin\theta\, G_{\mathcal{B}} w_\perp$, which retains $G_{\mathcal{B}} v_0$ rather than the core-subspace axis $G_{\mathcal{B}} v_0^{(\mathcal{B})}$; the two are generally not collinear.
\end{proof}

Empirically on 550B, post-hoc zeroing of \texttt{mHC} yields an inverted selectivity $\KLEH = 0.696$, whereas pre-Gram masking achieves $6.412$ (Table~\ref{tab:550b_kl}).

\subsection{Split-Precision Iterative Writing and Patch Specification}
\label{app:num_split}

Partitioning parameters into $\mathcal{M}_{\mathrm{bf16}}$, $\mathcal{M}_{\mathrm{fp32}}$, and $\mathcal{M}_{\mathrm{frozen}}$ with orthonormal basis $B$ on $\mathcal{M}_{\mathrm{bf16}} \cup \mathcal{M}_{\mathrm{fp32}}$ ($\Gamma_{\mathrm{bf16}} + \Gamma_{\mathrm{fp32}} = I$), \textbf{split-precision iterative residual writing} locks FP32 parameters exactly to $\mathbf{c}(s)$ and compensates half-ULP rounding iteratively solely inside $\mathcal{M}_{\mathrm{bf16}}$ using $\Gamma_{\mathrm{bf16}} = B_{\mathrm{bf16}}^\top B_{\mathrm{bf16}}$:
\begin{align}
  \theta^{(r)} &= \mathbf{1}_{\mathcal{M}_{\mathrm{bf16}}} \odot \mathrm{BF16}\!\left(\theta_0 + B \mathbf{c}_{\mathrm{bf16}}^{(r)}\right) + \mathbf{1}_{\mathcal{M}_{\mathrm{fp32}}} \odot \left(\theta_0 + B \mathbf{c}(s)\right) + \mathbf{1}_{\mathcal{M}_{\mathrm{frozen}}} \odot \theta_0, \label{eq:split_write} \\
  \mathbf{c}_{\mathrm{bf16}}^{(r+1)} &= \mathbf{c}_{\mathrm{bf16}}^{(r)} + \left(\mathbf{c}(s) - \Gamma_{\mathrm{bf16}}^{-1} B_{\mathrm{bf16}}^\top (\theta_{\mathrm{bf16}}^{(r)} - \theta_{0,\mathrm{bf16}})\right). \label{eq:split_update}
\end{align}
Upon convergence, the total dense-core projection hits $\mathbf{c}(s)$ exactly without the $8.7\times$ FP32 overdrive of scalar compensation (56.0\% vs.\ 6.5\%). Three parameter counts are distinct on 550B: (i) the editable dense core (571 shared tensors, 8.26B params, 1.50\% of 551.84B); (ii) weights whose values change after BF16 rounding (\textbf{164.7M}, or \textbf{0.030\%}); and (iii) the dense-format exported patch file (\textbf{12.9\,GB}; 13.3\,GB on 284B), loaded at serving startup with zero copy of routed experts or \texttt{Engram} \citep{kwon2023vllm}.

\subsection{Computational Cost of Empirical Fisher Eigendecomposition}
\label{app:num_cost}

With system-level optimization, offline extraction of the top-3 principal axes of the empirical Fisher matrix is lightweight. Table~\ref{tab:cost} summarizes the corpus size and wall-clock runtime of a single eigendecomposition across all five model scales on Ascend 910B NPUs; at every scale, the principal-angle cosine against high-precision reference solutions is at least $0.9992$. Once the weights are written, inference uses the original base architecture unchanged with zero additional computational overhead.

\begin{table}[h]
  \centering
  \caption{\textbf{Single-run empirical Fisher eigendecomposition runtime across five model scales} (Ascend 910B NPUs).}
  \label{tab:cost}
  \footnotesize
  \begin{tabular}{@{}lccc@{}}
    \toprule
    \textbf{Model} & \textbf{Hardware} & \textbf{Corpus Size} & \textbf{Solve Time} \\
    \midrule
    \textbf{\texttt{DeepSeek-V4.1-Flash} (550B)} & 32 NPUs (4$\times$8) & 4,096 traces (2.83M tokens) & \textbf{18.1 min} \\
    \textbf{\texttt{DeepSeek-V4.0-Flash} (284B)} & 32 NPUs (4$\times$8) & 4,096 traces (2.13M tokens) & \textbf{8.3 min} \\
    \textbf{\texttt{Qwen3.5-35B-A3B}} & 8 NPUs (1$\times$8) & 4,096 traces (6.25M tokens) & \textbf{11.7 min} \\
    \textbf{\texttt{Qwen3-8B}} & 8 NPUs (1$\times$8) & 2,048 traces (1.91M tokens) & \textbf{3.9 min} \\
    \textbf{\texttt{Qwen3-0.6B}} & 8 NPUs (1$\times$8) & 8,192 traces (5.44M tokens) & \textbf{1.5 min} \\
    \bottomrule
  \end{tabular}
\end{table}